\pdfoutput=1
\documentclass[10pt,twocolumn,letterpaper]{article}
\usepackage[pagenumbers]{cvpr}

\usepackage[T1]{fontenc}
\usepackage{multirow}
\usepackage{colortbl}
\usepackage{mathtools}
\usepackage{pifont}
\usepackage{tikz}
\usetikzlibrary{arrows.meta,positioning,calc}
\usepackage{pgfplots}
\pgfplotsset{compat=1.16}

\newcommand{\nFam}{8}        
\newcommand{\nReg}{19}       
\newcommand{\nTpl}{7}        
\newcommand{\nScn}{133}      
\newcommand{\nPrompt}{399}   
\newcommand{\nAnti}{20}      
\newcommand{\nAdm}{96}       

\newcommand{\cmark}{\textcolor{ForestGreen}{\ding{51}}}
\newcommand{\xmark}{\textcolor{BrickRed}{\ding{55}}}
\newcommand{\pmark}{\textcolor{Goldenrod}{\ding{108}}}

\DeclareMathOperator*{\argmin}{arg\,min}
\DeclarePairedDelimiter{\norm}{\lVert}{\rVert}

\newcommand{\bench}{\mbox{\textsc{TrajPhysBench}}\xspace}
\newcommand{\metric}{\mbox{TPA}\xspace}
\newcommand{\metricfull}{Trajectory--Physics Alignment\xspace}
\newcommand{\sshape}{\ensuremath{S_{\mathrm{geo}}}\xspace}
\newcommand{\slaw}{\ensuremath{S_{\mathrm{law}}}\xspace}
\newcommand{\sdyn}{\ensuremath{S_{\mathrm{dyn}}}\xspace}
\newcommand{\stime}{\ensuremath{S_{\mathrm{evt}}}\xspace}
\definecolor{rowgray}{gray}{0.92}

\newcommand{\ablAucMain}{0.77}

\newcommand{\ablAucSingle}{0.80}
\newcommand{\ablGeoAniso}{0.66}

\newcommand{\ablGeoMain}{0.71}
\newcommand{\ablGeoNoreg}{0.55}

\newcommand{\ablLawFree}{0.63}
\newcommand{\ablLawMain}{0.74}

\newcommand{\ablN}{672}

\newcommand{\detFaithfulMain}{114}

\newcommand{\detFaithfulOracle}{114}

\newcommand{\detFpMain}{38}

\newcommand{\detFpOracle}{0}

\newcommand{\detFprAnch}{0.41}

\newcommand{\detFprMain}{0.33}
\newcommand{\detFprMainPct}{33}

\newcommand{\detJHiMain}{0.52}

\newcommand{\detJHiOracle}{0.68}

\newcommand{\detJLoMain}{0.32}

\newcommand{\detJLoOracle}{0.59}

\newcommand{\detJMain}{0.41}

\newcommand{\detJOracle}{0.64}

\newcommand{\detTprAnch}{0.89}

\newcommand{\detTprMain}{0.75}
\newcommand{\detTprMainPct}{75}

\newcommand{\detTprOracle}{0.64}

\newcommand{\devPowerGeo}{0.67}
\newcommand{\devPowerKin}{0.67}
\newcommand{\devPowerLaw}{0.50}
\newcommand{\devPowerTim}{0.81}
\newcommand{\devWorstFrr}{4}

\newcommand{\exFaithfulTpa}{0.95}
\newcommand{\exLawDyn}{0.77}
\newcommand{\exLawEvt}{0.39}
\newcommand{\exLawGeo}{0.11}
\newcommand{\exLawLaw}{0.65}
\newcommand{\exLawTpa}{0.48}

\newcommand{\famFaithfulStack}{12}

\newcommand{\famFpStack}{11}

\newcommand{\fpAxisDyn}{13}
\newcommand{\fpAxisEvt}{6}
\newcommand{\fpAxisGeo}{20}
\newcommand{\fpAxisLaw}{19}
\newcommand{\fpTracked}{30}
\newcommand{\fpUntracked}{8}
\newcommand{\gateClaimed}{16}
\newcommand{\gateLawDetHigh}{0.80}
\newcommand{\gateLawDetLow}{0.24}
\newcommand{\gateLawDetMid}{0.47}
\newcommand{\gateLawfulRate}{0.5}
\newcommand{\gateLawfulRejected}{5}
\newcommand{\gateLawfulTotal}{950}
\newcommand{\gateRegimes}{19}

\newcommand{\onsetMeanMain}{0.39}

\newcommand{\onsetMedianMain}{0.23}

\newcommand{\percAllLost}{77}

\newcommand{\percCollFirstLost}{0}
\newcommand{\percCollFirstN}{126}
\newcommand{\percCollSecondLost}{73}
\newcommand{\percCollSecondLostPct}{58}

\newcommand{\percMovingLostPct}{7.2}
\newcommand{\percMovingMedian}{0.95}

\newcommand{\percSingleLost}{4}
\newcommand{\percSingleLostPct}{0.6}

\newcommand{\percSingleN}{672}

\newcommand{\percStaticLostPct}{9.4}
\newcommand{\percStaticMedian}{0.93}

\newcommand{\protocolHash}{6e39e617}
\newcommand{\scoreMinutes}{41}

\newcommand{\sevOracleGeoLow}{0.12}

\newcommand{\sevOracleLawHigh}{0.77}
\newcommand{\sevOracleLawLow}{0.21}

\newcommand{\tauDyn}{0.85}
\newcommand{\tauEvt}{0.45}
\newcommand{\tauGeo}{0.55}
\newcommand{\tauLaw}{0.50}

\newcommand{\tpaMedianZero}{0.91}
\newcommand{\tpaOracleMedianHigh}{0.65}
\newcommand{\tpaOracleMedianLow}{0.88}
\newcommand{\tpaOracleMedianMid}{0.77}
\newcommand{\tpaOracleMedianZero}{1.00}

\newcommand{\tprOracleTim}{0.80}

\newcommand{\typeAccMain}{40}
\newcommand{\typeAccOracle}{53}
\newcommand{\valAucAnch}{0.75}

\newcommand{\valAucHiMain}{0.81}

\newcommand{\valAucLoMain}{0.69}

\newcommand{\valAucMain}{0.75}
\newcommand{\valAucMainTr}{0.78}
\newcommand{\valAucOracle}{1.00}

\newcommand{\valFaithful}{114}
\newcommand{\valMoving}{377}
\newcommand{\valN}{798}

\newcommand{\valRhoHiMain}{0.44}

\newcommand{\valRhoLoMain}{0.31}

\newcommand{\valRhoMain}{0.38}

\newcommand{\valRhoOracle}{0.65}

\newcommand{\valScenes}{57}
\newcommand{\valTracked}{721}

\newcommand{\valViolated}{684}

\definecolor{cvprblue}{rgb}{0.21,0.49,0.74}
\usepackage[pagebackref,breaklinks,colorlinks,allcolors=cvprblue]{hyperref}

\def\paperID{}
\def\confName{arXiv}
\def\confYear{2026}

\title{\bench{}: Simulation-Grounded, Trajectory-Level Evaluation of\\
Physical Realism in Video Generation}

\author{Zerui Wang\\
{\tt\small xaiport@gmail.com}\\
{\small ORCID: \href{https://orcid.org/0000-0002-0403-3112}{0000-0002-0403-3112}}}

\begin{document}
\maketitle

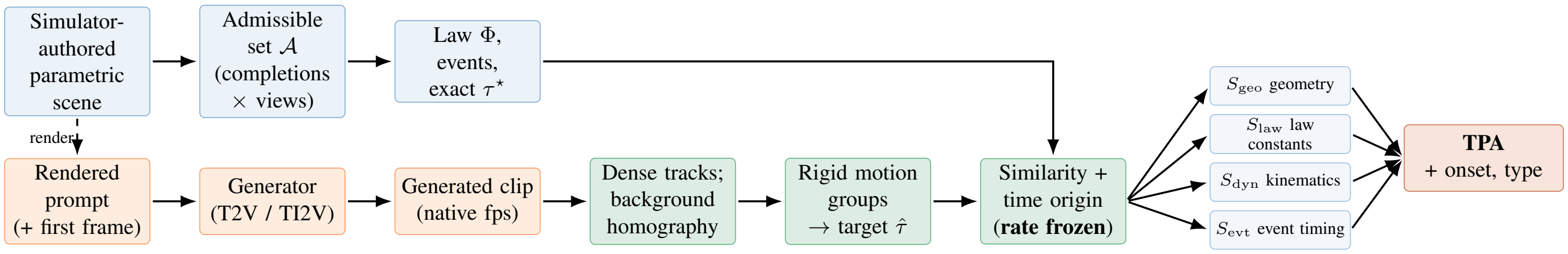
\begin{figure*}[t]
\centering
\resizebox{\textwidth}{!}{%
\begin{tikzpicture}[
  font=\small, >=Latex,
  box/.style={draw, rounded corners=2pt, align=center, minimum height=9.5mm, text width=19mm, inner sep=2.5pt},
  ref/.style={box, fill=cvprblue!10, draw=cvprblue!60},
  gen/.style={box, fill=Orange!12, draw=Orange!70},
  per/.style={box, fill=ForestGreen!12, draw=ForestGreen!60},
  sub/.style={draw, rounded corners=2pt, align=center, minimum height=5.5mm, text width=19mm, inner sep=1.5pt,
              fill=cvprblue!6, draw=cvprblue!45, font=\scriptsize},
  outb/.style={box, fill=BrickRed!10, draw=BrickRed!60, text width=21mm},
  arr/.style={->, thick, shorten >=1pt, shorten <=1pt},
]
\node[ref] (sim) at (0,2.0) {Simulator-authored\\ parametric scene};
\node[ref, right=7mm of sim] (adm) {Admissible set $\mathcal A$\\ (completions $\times$ views)};
\node[ref, right=7mm of adm] (law) {Law $\Phi$, events,\\ exact $\tau^\star$};
\node[gen] (prompt) at (0,0) {Rendered prompt\\ (+ first frame)};
\node[gen, right=7mm of prompt] (t2v) {Generator\\ (T2V / TI2V)};
\node[gen, right=7mm of t2v] (vid) {Generated clip\\ (native fps)};
\node[per, right=7mm of vid] (trk) {Dense tracks;\\ background homography};
\node[per, right=7mm of trk] (grp) {Rigid motion groups\\ $\to$ target $\hat\tau$};
\node[per, right=7mm of grp] (reg) {Similarity + time origin\\ (\textbf{rate frozen})};
\node[sub] (s1) at ($(reg.east)+(2.2,1.65)$) {\sshape\ geometry};
\node[sub, below=1.2mm of s1] (s2) {\slaw\ law constants};
\node[sub, below=1.2mm of s2] (s3) {\sdyn\ kinematics};
\node[sub, below=1.2mm of s3] (s4) {\stime\ event timing};
\node[outb] (tpa) at ($(s2.east)!0.5!(s3.east)+(1.9,0)$) {\textbf{\metric{}}\\ + onset, type};
\draw[arr] (sim) -- (adm);
\draw[arr] (adm) -- (law);
\draw[arr, dashed] (sim) -- node[left, font=\scriptsize, inner sep=1pt]{render} (prompt);
\draw[arr] (prompt) -- (t2v);
\draw[arr] (t2v) -- (vid);
\draw[arr] (vid) -- (trk);
\draw[arr] (trk) -- (grp);
\draw[arr] (grp) -- (reg);
\draw[arr] (law.east) -| ($(reg.north)+(0,0)$);
\foreach \s in {s1,s2,s3,s4} \draw[arr] (reg.east) -- (\s.west);
\foreach \s in {s1,s2,s3,s4} \draw[arr] (\s.east) -- (tpa.west);
\end{tikzpicture}%
}
\caption{\textbf{Overview of \bench{}.} Each scenario is authored in a physics simulator, which certifies that it is realizable and provides the admissible set of trajectories its prompt permits. The same specification is rendered into a prompt (and, for image-conditioned generation, a first frame of known scale). From a generated clip we track dense points, remove camera motion with a homography fitted to the tracks, and take the most salient rigidly moving group as the target. Registering it to the admissible references with a similarity transform and a time-\emph{origin} shift, at a frozen time \emph{rate}, yields the four sub-scores of \metric{} together with the onset and type of a violation, with no human or language model in the loop.}
\label{fig:teaser}
\end{figure*}

\begin{abstract}
Video generators render scenes that look real, but whether their motion obeys physics is hard to measure: human studies are slow and categorical, and multimodal-LLM critics miss most of the glitches viewers catch. \bench{} authors every test case in a physics simulator first and renders it into a prompt afterwards, so that even a text-only request comes with the trajectory its objects should follow and the family of trajectories its wording leaves open. Our metric, \metric{} (\metricfull), recovers the moving object's trajectory with dense point tracking and camera compensation, registers it to the simulated references with a similarity transform at a \emph{frozen} time rate, so that a wrong gravitational constant cannot be explained away by retiming, and reports path-geometry, law-constant, kinematic, and event-timing sub-scores together with a flag, an onset, and a failure type. This first version validates the instrument, under a protocol frozen before any generated video was scored. On held-out templates, the detection rule flags \gateLawfulRejected{} of \gateLawfulTotal{} lawful completions; on \valN{} rendered clips with known trajectories the median tracking error is below 1\% of the motion extent, with one specific failure, the second body of a collision; and for simulator-injected violations of known type and size, \metric{} reaches an ROC-AUC of \valAucOracle{} from exact trajectories and \valAucMain{} from trajectories recovered from video, where the frozen thresholds flag \detTprMainPct\% of violated but also \detFprMainPct\% of faithful clips. Perception, not the definition of the metric, is the current limit, and we report where it fails. The benchmark has \nScn{} scenarios in \nFam{} families with \nPrompt{} prompts and \nAnti{} counterfactual scenarios. Results for video generators are in progress and are not part of this version.
\end{abstract}

\section{Introduction}
\label{sec:intro}

Text-to-video (T2V) models now synthesize convincing multi-second clips~\cite{wan22,hunyuanvideo15,kling3,cosmospredict25} and are increasingly framed as \emph{world models}~\cite{worldmodelbench,kang2024howfar}. That ambition rests on a property the eye does not check: a clip can be flawless frame by frame while a ball falls at a third of Earth's gravity or a collision creates momentum. Visual and physical realism differ, and the gap between them is what a world model has to close~\cite{physicsiq,phygenbench}.

Measuring that gap has become the bottleneck. The most reliable signal is still human: in a recent large study, 83.3\% of exocentric and 93.5\% of egocentric clips from leading models contained at least one glitch a person could identify, while the best multimodal-LLM (MLLM) critics detected them barely above chance (Youden's $J$ of 19.1\% and 9.8\%)~\cite{physioneval}. Human protocols are costly and return categorical labels rather than which law broke and by how much; language-model critics scale but cannot yet be trusted with quantitative motion~\cite{physioneval,khanbayov2026physweep,thozhiyoor2026principia}. A third line of work therefore measures generated motion against physics directly, by continuing a recorded or simulated first frame and comparing the rollout with the true one~\cite{li2025pisa,jain2026rigidbench,yao2026applepi,upadhyay2026worldbench,tragoudaras2025morpheus}, or by reading single physical constants off the pixels~\cite{thozhiyoor2025slower,khanbayov2026physweep}. These protocols condition the generator on the reference, or probe one parameter at a time. Generation from text alone, the setting in which these models are mostly used, has no exact physical reference, because a sentence fixes neither where the scene sits, how large it appears, nor many of its initial conditions.

We address this by inverting the usual order of evaluation. Instead of writing a prompt and asking whether the resulting video looks right, we \textbf{author each scene in a physics simulator} and render the same specification into the prompt. The simulator certifies that the request is physically realizable and exports the trajectory every body should follow. Because words leave degrees of freedom open (``dropped from about 1.5 meters''), we also simulate the \emph{admissible set} of completions consistent with the wording and score a clip against its best-matching member, so that a model is not penalized for a choice the prompt did not pin down.

Scoring a clip then becomes trajectory recovery and comparison. We track dense points, remove camera motion with a homography fitted to all tracks, take the most salient rigidly moving group as the target, and register its trajectory to the admissible references with a similarity transform and a shift of the time \emph{origin} only. Keeping the time \emph{rate} fixed is essential: a free rate together with a free scale maps a fall under the wrong gravity exactly onto the right one. We characterize which constants remain identifiable (\cref{sec:ident}). The resulting score, \metric{} (\metricfull), combines path-geometry, law-constant, kinematic, and event-timing sub-scores, and its per-axis thresholds flag a clip, date the onset of the violation, and name its type.

A metric for physics should be validated against physics, and this first version of the paper is about that validation. All thresholds and scales were frozen before any generated video was scored; the frozen protocol is identified by a hash of the metric, simulator, and configuration sources (\texttt{\protocolHash}). We report three results, each on templates held out from calibration and threshold selection:
\begin{itemize}[leftmargin=1.2em,itemsep=1pt,topsep=2pt]
  \item \textbf{Lawful motion is accepted.} On simulated trajectories of independent lawful completions (new parameters, new viewpoints, tracking noise, a delayed start), the frozen thresholds flag \gateLawfulRejected{} of \gateLawfulTotal{} (\gateLawfulRate\%) across \gateRegimes{} regimes (\cref{sec:exp-protocol}).
  \item \textbf{Trajectories can be recovered.} On \valN{} rendered clips whose true trajectories are known, the median tracking error is \percStaticMedian\% of the motion extent with a static camera and \percMovingMedian\% with a moving one. The recovery fails in one specific place, the second body of a two-body collision, which we report rather than average away (\cref{sec:exp-perception}).
  \item \textbf{Known violations are measured end to end, and perception is the limiting factor.} On the same \valN{} clips, \valViolated{} of which carry a simulator-injected violation of known type, size, and onset, \metric{} computed from recovered trajectories separates violated from faithful clips with ROC-AUC \valAucMain{} (\valAucOracle{} from the simulator's own trajectories). At the frozen thresholds it flags \detTprMainPct\% of the violations, but also flags \detFpMain{} of the \detFaithfulMain{} faithful clips; with the simulator's trajectories the same rule flags \detFpOracle{} of them. The detection rule is therefore sound on exact trajectories and not yet calibrated for tracking noise (\cref{sec:exp-validation}).
\end{itemize}

\noindent\textbf{Scope of this version.} The benchmark comprises \nScn{} certified scenarios in \nFam{} families and \nReg{} regimes, each with three prompt phrasings and a rendered first frame, plus \nAnti{} counterfactual scenarios. The evaluation of video generators on these scenarios is in progress and is \emph{not} reported here: we give the pre-specified protocol and the measured cost of running five open models (\cref{sec:exp-generators}), and no model scores or rankings. Comparisons with learned quality metrics and MLLM critics on the controlled clips, and a check on real recordings, are likewise planned and listed in \cref{sec:exp-roadmap}. We release this version to document the benchmark design, the metric, and its validation, including its current limitations, before any model result exists.

\section{Related Work}
\label{sec:related}

\noindent\textbf{Benchmarks judged by people or language models.}
Early video metrics summarize appearance and alignment (FVD~\cite{fvd}, CLIPScore~\cite{clipscore}); suites such as VBench~\cite{vbench,vbench2} factor quality into axes like motion smoothness but do not test a physical law. Physics benchmarks pair curated prompts with human ratings or MLLM judges: VideoPhy and VideoPhy-2 separate caption adherence from physical commonsense~\cite{videophy,videophy2}; PhyGenBench~\cite{phygenbench}, T2VPhysBench~\cite{guo2025t2vphysbench}, and PhyWorldBench~\cite{phyworldbench} organize prompts by law and include counterfactual or anti-physics requests judged pass/fail; PhyGround~\cite{lin2026phyground} decomposes laws into observable sub-questions and trains an open physics judge; PQSG~\cite{pothiraj2026pqsg} and PhyProbe~\cite{ku2026phyprobe} refine question-based protocols. Physion-Eval~\cite{physioneval} collects expert reasoning traces with timestamps and categories and shows that MLLM critics miss most human-visible glitches, a finding echoed by parameter- and relation-level probes~\cite{khanbayov2026physweep,thozhiyoor2026principia} and by reference-free statistics of frozen visual features~\cite{interno2026geophys}. In all of these, the expectation a clip is judged against is a sentence or a person's impression.

\noindent\textbf{Physically referenced evaluation.}
A growing line compares generated motion with physics itself. Some protocols ground the test in real recordings, as in Physics-IQ~\cite{physicsiq,radsch2026piqverified}, Morpheus~\cite{tragoudaras2025morpheus}, GAUGE~\cite{wang2026gauge}, and Principia~\cite{thozhiyoor2026principia}, using frame-level agreement, conservation residuals, fitted equation forms, or calibration-free ratios between paired objects. Others render simulated rollouts and ask an image- or video-conditioned model to continue them: PISA~\cite{li2025pisa} for drops, RigidBench~\cite{jain2026rigidbench} for rigid-body interactions with 6-DoF ground truth, Apple-$\pi$~\cite{yao2026applepi} for law-annotated cases, and WorldBench~\cite{upadhyay2026worldbench} and PhyParam-Bench~\cite{li2026phyparam} for parameter-labelled scenes. A third group reads physical constants off the pixels: generated objects fall with sub-Earth effective gravity~\cite{thozhiyoor2025slower}, realized parameters drift toward seed-dependent defaults rather than requested values~\cite{khanbayov2026physweep}, and simulated velocities serve as post-training rewards~\cite{le2025newtonrewards}; a concurrent text-to-video benchmark, also named PhysEval, scores prompts against numeric targets~\cite{physevalgithub2026}. These works establish that law-level error is real and measurable; they condition the generator on the reference, or target one parameter at a time.

\noindent\textbf{What \bench{} adds.}
We give \emph{text-only} prompts a simulated reference by rendering each prompt from a simulator-authored scene and searching the admissible completions its wording allows; we register recovered trajectories at a frozen time rate, which is what keeps law constants identifiable (\cref{sec:ident}); one registration yields geometry, law, kinematic, and timing errors together with onset and failure type; and law-\emph{violating} requests (reversed gravity, restitution above one, negative damping), which earlier anti-physics suites judge pass/fail~\cite{phyworldbench,guo2025t2vphysbench,bai2025impossible}, are simulated so that a clip can be scored against both the lawful and the counterfactual trajectory. We validate the metric against typed, simulator-injected violations rather than human labels, a design that also allows learned metrics and MLLM critics~\cite{physioneval,motamed2025travl} to be compared on exactly the same clips. Finally, we report where the pipeline fails: the regimes in which a law violation is not detectable without a scale anchor, the cases the tracker loses, and the gap between scoring exact and recovered trajectories.

\noindent\textbf{Perception and simulation components.}
We rely on dense point tracking~\cite{cotracker3} and on standard numerical integration and a rigid-body engine~\cite{mujoco} for authoring scenes; we contribute the protocol that composes them into a measurement.

\section{The \bench{} Benchmark}
\label{sec:benchmark}

\bench{} rests on one commitment: every test case carries a quantitative, simulator-derived statement of what physically correct motion looks like. We admit only phenomena whose physics is carried by a well-defined trajectory (a path, a speed, an event time), because that is what can be both simulated and recovered from pixels. Optics, thermodynamics, and other phenomena without an object trajectory are left to other protocols.

\subsection{Families, Regimes, and Scenes}
\label{sec:taxonomy}
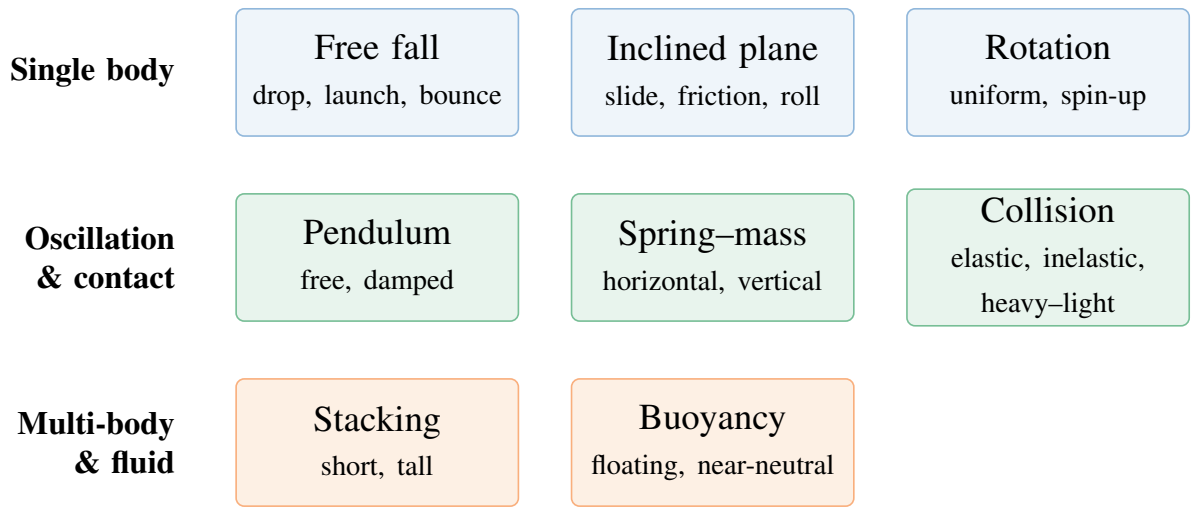
\begin{figure}[t]
\centering
\resizebox{\columnwidth}{!}{%
\begin{tikzpicture}[
  font=\small,
  fam/.style={draw, rounded corners=2pt, align=center, minimum height=11mm, text width=23mm, inner sep=2pt},
  kin/.style={fam, fill=cvprblue!8,     draw=cvprblue!55},
  intr/.style={fam, fill=ForestGreen!8, draw=ForestGreen!55},
  cont/.style={fam, fill=Orange!10,     draw=Orange!60},
  tier/.style={align=right, text width=20mm, font=\footnotesize\bfseries},
]
\node[tier] at (-2.75,3.2) {Single body};
\node[tier] at (-2.75,1.6) {Oscillation\\ \& contact};
\node[tier] at (-2.75,0.0) {Multi-body\\ \& fluid};
\node[kin] at (0,3.2)   {Free fall\\ {\scriptsize drop, launch, bounce}};
\node[kin] at (2.9,3.2) {Inclined plane\\ {\scriptsize slide, friction, roll}};
\node[kin] at (5.8,3.2) {Rotation\\ {\scriptsize uniform, spin-up}};
\node[intr] at (0,1.6)   {Pendulum\\ {\scriptsize free, damped}};
\node[intr] at (2.9,1.6) {Spring--mass\\ {\scriptsize horizontal, vertical}};
\node[intr] at (5.8,1.6) {Collision\\ {\scriptsize elastic, inelastic, heavy--light}};
\node[cont] at (0,0.0)   {Stacking\\ {\scriptsize short, tall}};
\node[cont] at (2.9,0.0) {Buoyancy\\ {\scriptsize floating, near-neutral}};
\end{tikzpicture}%
}
\caption{\textbf{The \nFam{} families and \nReg{} regimes of this version.} Each regime has \nTpl{} scene templates (an object and a setting), split into calibration, development, and test templates; one instance per template gives \nScn{} scenarios and, with three phrasings, \nPrompt{} prompts.}
\label{fig:taxonomy}
\end{figure}

This version contains \nFam{} families and \nReg{} dynamical regimes (\cref{fig:taxonomy}): \emph{free fall} (a drop onto a soft floor, a launch off an edge, repeated bouncing), the \emph{inclined plane} (frictionless, frictional, rolling), \emph{rotation} (uniform, spinning up), the \emph{pendulum} (undamped, damped), \emph{spring--mass} oscillators (horizontal, vertical), two-body \emph{collisions} (elastic, inelastic, heavy on light), toppling \emph{stacks} (short, tall), and \emph{buoyancy} (floating, near-neutral). Each regime is realized by \nTpl{} scene templates that pair an object with a setting (a golf ball on a tiled floor, a curling stone on an ice ramp, a balsa block dropped into a tank). A template fixes the parameters its object implies: a superball rebounds more than a tennis ball, and cork floats higher than oak. Instantiating a template samples the remaining parameters (drop heights, ramp angles and lengths, string lengths, speeds) from physically sensible ranges, giving \nScn{} base scenarios. Two continuum families, liquid pouring and granular collapse, are authored as templates but their particle-solver references are not yet verified; they are excluded from every number in this paper.

\noindent\textbf{Simulation and certification.}
Falls, pendulums, springs, floating bodies, and one-dimensional collisions are integrated with semi-implicit Euler steps of $10^{-4}$\,s, with floor restitution, rolling deceleration, damping, and an instantaneous restitution impulse where the regime calls for them; uniform and accelerating rotation and motion down an incline to a stopper have closed forms; stacks are simulated in MuJoCo~\cite{mujoco} with a 2\,ms step. References are sampled at 30\,Hz over the scenario's event window (1.2--4\,s). An instance is kept only if its solution is finite, the target's path spans at least 3\,cm, and all bodies stay within a 20\,m envelope; all \nScn{} base and \nAnti{} counterfactual scenarios pass. Because every parameter is set explicitly, two covariates that prior work estimates with an LLM~\cite{physioneval} are read off the simulation: \emph{intensity} (the target's peak speed) and \emph{dynamics} (the 95th-percentile acceleration over peak speed).

\noindent\textbf{Splits.}
Within each regime the seven templates are split by index into calibration (two), development (two), and test (three). Scales are calibrated on the first group, thresholds are chosen on the second, and every validation result in \cref{sec:exp} uses the third, so no object or setting is shared between fitting and testing.

\subsection{Prompts and Admissible Sets}
\label{sec:prompts}
Each scenario is rendered into three phrasings. \textbf{Action} states the setup with coarse initial conditions, a static camera, and real-time playback: ``A golf ball is dropped from rest about 1.5 meters above the ground, falling onto a hard tiled floor. Static side-view camera; the whole motion stays in frame. Real-time speed, no slow motion.'' \textbf{Consequence} inserts the qualitative outcome without any number (``It falls straight down, speeding up, then bounces several times, each bounce lower and shorter than the one before, until it comes to rest.''). \textbf{Cinematic} replaces the camera clause with lighting and lens detail and a locked-off shot at real-time speed. Rotation scenes ask for a camera looking straight at the object instead of a side view. Requesting real-time playback matters because the metric treats the clock as physical (\cref{sec:ident}). This yields \nPrompt{} prompts.

Words leave degrees of freedom open. ``About 1.5 meters'' commits a drop height to a rounding band (here 1.25--1.75\,m), not a value, and many quantities, such as a launch speed or a spring constant, are not stated at all. For each scenario we define the \emph{admissible box}: the rounding band of every stated value and the template range of every implied one. The admissible set $\mathcal A_s$ is the set of trajectories obtained by simulating any parameter choice in this box and viewing it from any horizontal azimuth up to $55^\circ$, in either left--right orientation. We represent it by a bank of \nAdm{} references (the scenario itself and 15 further draws from the box, each at azimuths $0^\circ$, $35^\circ$, $55^\circ$ and mirrored), which seeds a continuous search over the box during scoring (\cref{sec:register}).

\subsection{Text- and Image-Conditioned Generation}
\label{sec:conditioning}
In the \textbf{T2V} setting the model receives only a prompt. In the \textbf{TI2V} setting it also receives a rendered first frame of the scenario. This fixes the starting configuration and, because the render's camera is known, the metric scale of the clip in meters per pixel, provided the model keeps the frame's aspect ratio. TI2V thus separates two failures, inventing a plausible starting state versus rolling out correct dynamics from a given one, and supplies the scale anchor under which absolute constants such as $g$ become identifiable from shape alone (\cref{sec:ident}).

\subsection{Counterfactual Track}
\label{sec:antiphysics}
Many ``impossible'' requests can still be simulated. For \nAnti{} scenarios (four per kind) the prompt asks for a law-violating outcome, and we simulate it: a dropped object that accelerates upward ($g\to-g$), a ball that bounces higher each time (restitution $1.15$), a pendulum whose swing grows (negative damping), a collision in which the bodies separate faster than they approached (restitution $1.5$), and a block that slides up a ramp on its own. Each such scenario therefore has a counterfactual reference $\tau^\star_{\mathrm{anti}}$ next to the lawful reference $\tau^\star_{\mathrm{phys}}$ of its base scene. Scoring a clip against both separates compliance with the request from reversion to familiar physics; requests with no consistent dynamics are excluded.

\begin{table}[t]
\centering
\caption{\textbf{\bench{} and representative physics evaluations} (our reading of each paper). \emph{Gen.}: generation input the reference supports (T2V: text only; I2V: conditioned on the reference's frames). \emph{Obj.}: no human or LLM judgment; \emph{Cont.}: continuous score; \emph{Law}: law-level read-out; \emph{Time}: localizes when a violation occurs. \cmark/\pmark/\xmark: yes/partial/no.}
\label{tab:comparison}
\setlength{\tabcolsep}{3pt}
\resizebox{\columnwidth}{!}{%
\begin{tabular}{l c l cccc}
\toprule
\textbf{Benchmark} & \textbf{Gen.} & \textbf{Reference} & \textbf{Obj.} & \textbf{Cont.} & \textbf{Law} & \textbf{Time} \\
\midrule
VideoPhy~\cite{videophy}                & T2V  & human            & \xmark & \xmark & \pmark & \xmark \\
PhyGenBench~\cite{phygenbench}          & T2V  & human\,+\,VLM    & \xmark & \pmark & \cmark & \xmark \\
PhyWorldBench~\cite{phyworldbench}      & T2V  & human\,+\,MLLM   & \xmark & \xmark & \pmark & \xmark \\
Physion-Eval~\cite{physioneval}         & both & expert humans    & \xmark & \pmark & \pmark & \cmark \\
PhyGround~\cite{lin2026phyground}       & I2V  & human\,+\,VLM    & \xmark & \pmark & \cmark & \xmark \\
Physics-IQ~\cite{physicsiq}             & I2V  & real video       & \pmark & \cmark & \pmark & \pmark \\
Morpheus~\cite{tragoudaras2025morpheus} & I2V  & real experiments & \pmark & \cmark & \pmark & \pmark \\
PISA~\cite{li2025pisa}                  & I2V  & real\,+\,sim.\ drops & \cmark & \cmark & \xmark & \xmark \\
RigidBench~\cite{jain2026rigidbench}    & I2V  & sim.\ rollout    & \cmark & \cmark & \pmark & \xmark \\
Apple-$\pi$~\cite{yao2026applepi}       & I2V  & sim.\,+\,real, law-annotated & \cmark & \cmark & \cmark & \xmark \\
PhysWeep~\cite{khanbayov2026physweep}   & both & closed-form sweep & \cmark & \cmark & \cmark & \xmark \\
\midrule
\rowcolor{rowgray}
\textbf{\bench{} (ours)}                & both & \textbf{sim.\ admissible set} & \cmark & \cmark & \cmark & \cmark \\
\bottomrule
\end{tabular}}
\end{table}

\subsection{Is a Simulated Reference Valid for Real-Looking Video?}
\label{sec:validity}
\metric{} scores adherence to a law, not appearance, and the laws of motion are the same in the simulator and in the world a faithful clip depicts. Everything a simulator should not dictate (image position, apparent size, viewpoint, the moment the clock starts, and the parameters the prompt leaves open) is absorbed by registration and the admissible set. This argument is not yet backed by measurements on real recordings: such a check needs clips with documented scale, a trustworthy capture clock, and complete event windows, and it is part of the planned work (\cref{sec:exp-roadmap}).

\section{Trajectory--Physics Alignment}
\label{sec:method}

Given a clip generated for a \bench{} prompt, \metric{} measures how faithfully its motion obeys the scenario's physics: we recover the moving object's trajectory (\cref{sec:recover}), register it to the admissible references (\cref{sec:register}), and compare the two along four axes (\cref{sec:tpa}). A scenario $s$ provides an admissible set $\mathcal{A}_s$ of reference trajectories and a law read-out $\Phi_s$. We seek an evaluator $E(V,s)\in[0,1]$ that involves no human or language model, is deterministic given the tracker's weights, is invariant to what the prompt leaves unconstrained (image position, apparent size, viewpoint within bounds, and the moment the clock starts) but \emph{not} to the playback rate, which the law fixes, and decreases with the error of $\Phi_s$.

\subsection{Recovering the Moving-Object Trajectory}
\label{sec:recover}
We decode the clip at its native frame rate, so that time is measured in seconds, downscale frames to at most 640 pixels on the longer side, and track two $40\times40$ grids of points seeded on the first and middle frames with CoTracker3~\cite{cotracker3}, backward as well as forward. \emph{Camera compensation}: generators pan and zoom freely. Because the moving object carries a minority of the tracked points, a homography fitted with RANSAC to the tracks shared between a frame and the first frame captures the camera; we map every track into the first frame's view, chaining through the previous frame when too few tracks are shared. \emph{Target selection}: among tracks that still move after stabilization (amplitude above 3\% of the frame diagonal), we link those that stay mutually rigid (relative offsets constant to within 1.5\% of the diagonal) and rank the resulting groups by size times amplitude. The top group is the target; for collisions we keep the top two, ordered by when they start moving, and for a toppling stack the group that starts highest. The trajectory $\hat\tau=\{(\hat{\mathbf p}_n,t_n)\}$ is the per-frame median of the group's tracks, with the image $y$-axis flipped to point up. A clip counts as \emph{tracked} if such a group exists and is visible in at least 30\% of the frames; otherwise all four sub-scores are zero and the clip is reported as untracked. This is a statement about tracking, not about whether the right object was generated.

\subsection{Registration at a Frozen Time Rate}
\label{sec:register}
A generated clip is longer than a scenario's event window and starts it at an arbitrary moment. We align $\hat\tau$ to a reference $\tau^\star$ with an isotropic similarity $g(\mathbf p)=s\mathbf R\mathbf p+\mathbf b$ and a shift $\beta$ of the time \emph{origin}, using the samples that overlap the reference window $W$:
\begin{equation}
\label{eq:register}
\big(g^\star,\beta^\star\big)=
\argmin_{s>0,\,\mathbf R,\,\mathbf b,\,\beta}\;
\frac{2-c_\beta}{D\,|N_\beta|}\sum_{n\in N_\beta}\norm[\big]{g(\hat{\mathbf p}_n)-\mathbf p^\star(t_n+\beta)},
\end{equation}
where $N_\beta=\{n: t_n+\beta\in W\}$, $c_\beta\in[0.6,1]$ is the fraction of $W$ these samples cover (at least $60\%$ is required), and $D$ is the extent (bounding-box diagonal) of the matched part of the reference. When the reference starts at rest (a release or a drop), the clip's own motion onset must coincide with the reference's within $0.12$\,s, so a clip cannot be matched by cutting into the middle of its motion. The spatial part has Umeyama's closed form~\cite{umeyama} with a proper rotation, limited to a camera roll of $\pm30^\circ$ except for rotation scenes; $\beta$ is searched coarse-to-fine. When the clip's metric scale is known (TI2V, controlled renders), $s$ is fixed and $\mathbf R=\mathbf I$.

The transform is the tightest one that absorbs what a prompt leaves unconstrained (where a clip sits, how large it appears, its viewpoint, and when its clock starts) and nothing that physics fixes. Allowing more, such as an anisotropic stretch or a free time rate, lets registration manufacture agreement; \cref{sec:exp-validation} measures the effect of both relaxations.

\noindent\textbf{Searching the admissible set.} The score of a clip is its best score over $\mathcal A_s$. Starting from the best member of the \nAdm{}-reference bank (and its mirror image, and for oscillators a member matched to the clip's period), a coordinate-wise search over the admissible box and the viewing azimuth refines the reference, maximizing \metric{} itself. The reported sub-scores, read-outs, and diagnosis are those against the refined reference $\tau^\star$. In the scale-anchored setting the single simulated scenario is the reference.

\subsection{Identifiability: What the Score Can Recover}
\label{sec:ident}
A dimensionful constant transforms with spatial scale $s$ and time rate $\alpha$ according to its units; gravity maps as $g\mapsto(s/\alpha^2)\,g$. A single fall $y=\tfrac12 gt^2$ carries no intrinsic length or time, so under a free $(s,\alpha)$ a wrong-gravity trajectory aligns exactly onto the right one and the error vanishes from every axis. Freezing $\alpha$ removes the time half of this orbit; what remains is identified in three regimes. \emph{(i) Anchored scale}: when meters per pixel are known, constants are fitted on the metric trajectory (\eg $g$ from the parabola of the first flight). \emph{(ii) A stated length and a real clock}: without an anchor, a length the prompt commits to (drop height $h$, ramp length $L$) and the clip's real time still pin the constant, \eg $\hat g=2h/t_f^2$ from the time of flight to the floor and $\hat a=2L/t^2$ from the time down the ramp; the length is known only up to its rounding band, which bounds the sensitivity. \emph{(iii) Otherwise}, only scale-free signatures remain, such as the consistency of constant acceleration. Periods, restitution, and amplitude ratios are time- or ratio-valued and identifiable without a scale. \Cref{sec:exp-protocol} shows the consequence empirically: violations of period-like constants are detected at small severities, whereas a mis-scaled gravity in an unanchored fall or slide is detected only when large.

\subsection{The \metric{} Score}
\label{sec:tpa}
\metric{} combines four sub-scores in $[0,1]$. Trajectories and references are smoothed with the same 0.1\,s moving average before differentiation.

\noindent\textbf{(i) Geometry.} With $\tilde{\mathbf p}=g^\star(\hat{\mathbf p})$,
$\sshape=\exp\!\big(-\tfrac{1}{|N|D}\sum_n\|\tilde{\mathbf p}_n-\mathbf p^\star(t_n+\beta^\star)\|\,/\,\sigma_{\mathrm{geo}}\big)$.

\noindent\textbf{(ii) Law constants.} A family-specific read-out $\Phi$ returns interpretable constants: gravity and restitution for falls, the acceleration for ramps, the period for rotation, the period and the late-to-early amplitude ratio for pendulums and springs, restitution and the momentum residual for collisions, the retained height for stacks, and the settling ratio and bobbing period for floating bodies (\cref{sec:app-metric}). With $\hat\theta=\Phi(\tilde\tau)$ and $\theta^\star=\Phi(\tau^\star)$,
\begin{equation}
\slaw=\exp\!\Big(-\frac{1}{|\theta|}\sum_i\frac{|\hat\theta_i-\theta^\star_i|}{\max(|\theta^\star_i|,\,0.1)}\Big/\sigma_{\mathrm{law}}\Big),
\end{equation}
where the floor keeps constants near zero (the restitution of a perfectly inelastic collision) from dominating, and a constant that can be read on only one of the two trajectories counts as a relative error of one. For collisions the momentum residual enters as a separate factor $\exp(-r_{\mathrm{mom}})$.

\noindent\textbf{(iii) Kinematics.} With $c(\mathbf u,\mathbf w)=\tfrac12(1+\cos\angle(\mathbf u,\mathbf w))$ the cosine similarity of stacked finite-difference profiles mapped to $[0,1]$, $\sdyn=\tfrac12[c(\hat{\mathbf v},\mathbf v^\star)+c(\hat{\mathbf a},\mathbf a^\star)]$. This axis has no scale parameter.

\noindent\textbf{(iv) Event timing.} Family-specific detectors find salient events on both trajectories: release, floor impacts, turning points, arrival at an end stop, the struck body starting to move, toppling and landing, the deepest plunge. Events are matched in both directions to the nearest event of the same type, and $\stime$ is the mean of $\exp(-|\hat t_e-t^\star_e|/\sigma_t)$ over all events of either trajectory, with an unmatched event contributing $0$. A missing expected event and a spurious extra one are thus both penalized.

\noindent\textbf{Aggregation and calibration.}
$\metric=\tfrac14(\sshape+\slaw+\sdyn+\stime)$; the geometric mean $\metric_\times$ is reported where a conjunctive reading is wanted. The three scales $\sigma$ are set per family, once, on simulated scenes of the calibration templates: each violation type of \cref{sec:setup} is injected at severity $0.3$ and the scale of its axis is chosen so that the median injected clip scores $0.5$ there. No development, test, or generated clip is used. Equal additive weights are kept so that a depressed component reads off directly as the failure mode.

\subsection{From Score to Diagnosis}
\label{sec:diagnosis}
\noindent\emph{Detection.} A clip is flagged when any sub-score falls below its threshold, so the axis that fired is known. The four thresholds were chosen once, on the development templates, over a $0.05$ grid: the combination flagging the most injected violations, averaged over regimes, violation types, and severities, subject to flagging at most $5\%$ of the lawful completions of every regime. They are $(\tau_{\mathrm{geo}},\tau_{\mathrm{law}},\tau_{\mathrm{dyn}},\tau_{\mathrm{evt}})=(\tauGeo,\tauLaw,\tauDyn,\tauEvt)$.
\emph{Onset.} We re-fit the spatial map on the first quarter of the matched window, before most violations begin, and report the first time the residual leaves a corridor of $3\%$ of the reference extent. A whole-window fit spreads the error over the clip and reports onsets late. No onset is reported for two-body collisions.
\emph{Type.} Each violation type leaves a characteristic pattern of deficits $(1-S_j)_j$ (a distorted path depresses mainly \sshape, an inserted pause mainly \stime). We attribute a flagged clip to the type whose mean calibration-set pattern, per family, is closest in cosine similarity.
\emph{Severity.} The deficits are graded, not binary. Because every read-out is computed from the recovered motion, the diagnosis cannot drift from the visual evidence; it can, however, inherit the tracker's errors, which \cref{sec:exp-validation} quantifies.

\noindent\textbf{Implementation.} Tracking a clip takes about one minute on an A100 GPU and peaks at 39\,GB for the longest clips (145 frames); registration, admissible-set search, and scoring run on CPU (scoring the \valN{} controlled clips under eight variants took \scoreMinutes{} minutes on a ten-core laptop). Given fixed tracker weights the pipeline is deterministic. The protocol (metric, simulators, family definitions, and the controlled-set generator) is fingerprinted by a hash of its sources, and scores are accepted into tables only when they carry the frozen fingerprint.

\section{Experiments}
\label{sec:exp}

All results in this section use the frozen protocol and the test templates only. We ask, in order: does the detection rule accept lawful motion and catch law violations when trajectories are exact (\cref{sec:exp-protocol}); can trajectories be recovered from video (\cref{sec:exp-perception}); and what survives when the two are chained (\cref{sec:exp-validation})? \Cref{sec:exp-generators} gives the protocol and measured cost of the generator study, whose results are not part of this version.

\subsection{Setup}
\label{sec:setup}
\noindent\textbf{Controlled clips.} A metric for physics needs physical ground truth. For each of the \valScenes{} scenarios of the test templates (three per regime) we render 14 clips with the benchmark's renderer: two faithful ones, with a static and a moving camera, and twelve carrying one injected violation of four types at three severities $\delta\in\{0.15,0.3,0.5\}$. \emph{Law}: one law constant is changed and the scene re-simulated (gravity or fluid density scaled by $1\pm\delta$, an oscillator that gains energy, a rotation that acquires an angular acceleration, a restitution of $1+\delta$). \emph{Geometry}: the path is bent sideways by $\delta/2$ of its extent. \emph{Kinematics}: the same path is traversed with a warped speed profile. \emph{Timing}: a pause is inserted at the moment of peak acceleration. Violated clips get a smooth synthetic pan and zoom with probability one half. This gives \valN{} clips, \valFaithful{} faithful and \valViolated{} violated, \valMoving{} with a moving camera; the type, severity, and onset of every violation are known by construction (\cref{sec:app-controlled}).

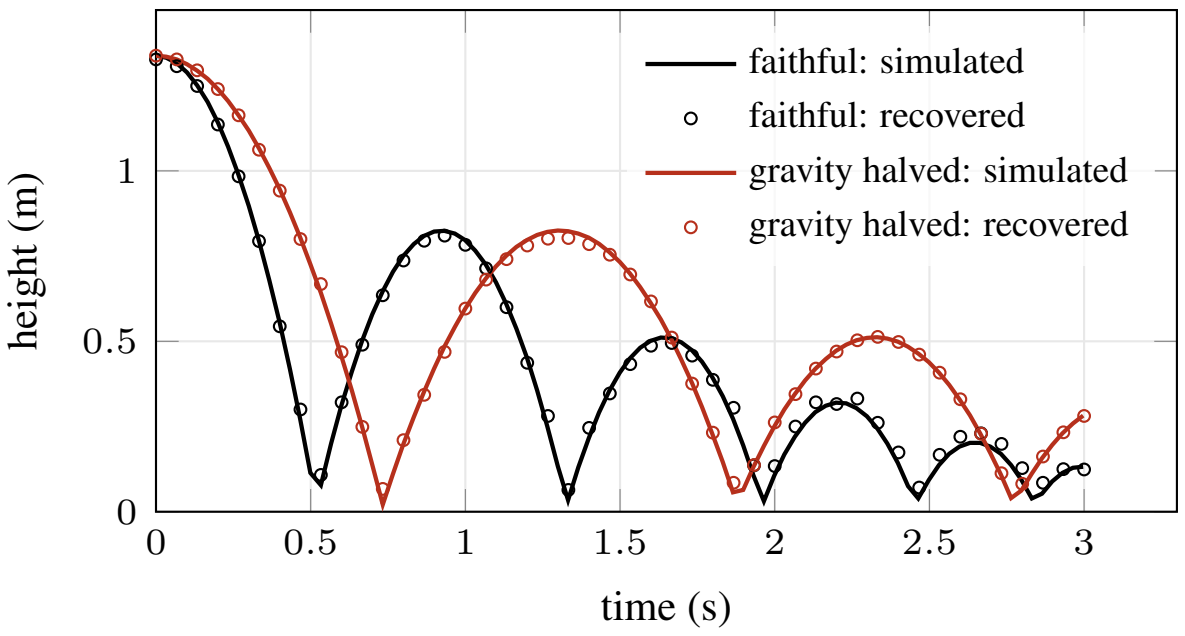
\begin{figure}[t]
\centering
\begin{tikzpicture}
\begin{axis}[
  width=\columnwidth, height=4.9cm,
  xlabel={time (s)}, ylabel={height (m)},
  xmin=0, ymin=0,
  label style={font=\footnotesize}, tick label style={font=\scriptsize},
  legend style={font=\scriptsize, at={(0.98,0.97)}, anchor=north east, draw=none, fill opacity=0.7, text opacity=1},
  legend cell align=left, grid=both, grid style={gray!18},
]

\addplot[black, thick] coordinates {(0.000,1.338) (0.033,1.332) (0.067,1.316) (0.100,1.289) (0.133,1.251) (0.167,1.202) (0.200,1.142) (0.233,1.071) (0.266,0.990) (0.300,0.897) (0.333,0.794) (0.366,0.680) (0.400,0.554) (0.433,0.418) (0.466,0.272) (0.499,0.114) (0.533,0.078) (0.566,0.200) (0.599,0.311) (0.633,0.411) (0.666,0.501) (0.699,0.579) (0.733,0.647) (0.766,0.704) (0.799,0.750) (0.833,0.785) (0.866,0.809) (0.899,0.822) (0.932,0.824) (0.966,0.816) (0.999,0.797) (1.032,0.766) (1.066,0.725) (1.099,0.673) (1.132,0.610) (1.165,0.537) (1.199,0.452) (1.232,0.356) (1.265,0.250) (1.299,0.133) (1.332,0.034) (1.365,0.130) (1.399,0.216) (1.432,0.291) (1.465,0.354) (1.499,0.408) (1.532,0.450) (1.565,0.481) (1.598,0.501) (1.632,0.511) (1.665,0.509) (1.698,0.497) (1.732,0.474) (1.765,0.440) (1.798,0.395) (1.832,0.339) (1.865,0.273) (1.898,0.195) (1.931,0.107) (1.965,0.031) (1.998,0.105) (2.031,0.168) (2.065,0.220) (2.098,0.261) (2.131,0.292) (2.165,0.311) (2.198,0.320) (2.231,0.318) (2.264,0.304) (2.298,0.280) (2.331,0.245) (2.364,0.200) (2.398,0.143) (2.431,0.075) (2.464,0.039) (2.498,0.093) (2.531,0.137) (2.564,0.170) (2.597,0.191) (2.631,0.202) (2.664,0.202) (2.697,0.191) (2.731,0.170) (2.764,0.137) (2.797,0.094) (2.831,0.039) (2.864,0.053) (2.897,0.089) (2.930,0.114) (2.964,0.129) (2.997,0.132)};
\addplot[black, only marks, mark=o, mark size=1.1pt] coordinates {(0.000,1.327) (0.067,1.307) (0.133,1.249) (0.200,1.136) (0.267,0.984) (0.333,0.794) (0.400,0.544) (0.467,0.300) (0.533,0.108) (0.600,0.321) (0.667,0.490) (0.733,0.635) (0.800,0.737) (0.867,0.795) (0.933,0.810) (1.000,0.783) (1.067,0.714) (1.133,0.600) (1.200,0.437) (1.267,0.281) (1.333,0.064) (1.400,0.246) (1.467,0.347) (1.533,0.433) (1.600,0.487) (1.667,0.495) (1.733,0.458) (1.800,0.387) (1.867,0.305) (1.933,0.136) (2.000,0.134) (2.067,0.250) (2.133,0.321) (2.200,0.316) (2.267,0.332) (2.333,0.261) (2.400,0.174) (2.467,0.071) (2.533,0.167) (2.600,0.220) (2.667,0.230) (2.733,0.199) (2.800,0.128) (2.867,0.085) (2.933,0.125) (3.000,0.124)};
\addplot[BrickRed, thick] coordinates {(0.000,1.338) (0.033,1.335) (0.067,1.327) (0.100,1.313) (0.133,1.294) (0.167,1.270) (0.200,1.240) (0.233,1.205) (0.266,1.164) (0.300,1.118) (0.333,1.066) (0.366,1.009) (0.400,0.946) (0.433,0.878) (0.466,0.805) (0.499,0.726) (0.533,0.642) (0.566,0.552) (0.599,0.457) (0.633,0.356) (0.666,0.250) (0.699,0.138) (0.733,0.021) (0.766,0.111) (0.799,0.197) (0.833,0.277) (0.866,0.351) (0.899,0.420) (0.932,0.484) (0.966,0.542) (0.999,0.595) (1.032,0.642) (1.066,0.684) (1.099,0.720) (1.132,0.751) (1.165,0.777) (1.199,0.797) (1.232,0.812) (1.265,0.821) (1.299,0.825) (1.332,0.823) (1.365,0.816) (1.399,0.804) (1.432,0.786) (1.465,0.762) (1.499,0.733) (1.532,0.699) (1.565,0.659) (1.598,0.614) (1.632,0.564) (1.665,0.508) (1.698,0.446) (1.732,0.379) (1.765,0.307) (1.798,0.229) (1.832,0.146) (1.865,0.057) (1.898,0.064) (1.931,0.131) (1.965,0.193) (1.998,0.249) (2.031,0.300) (2.065,0.345) (2.098,0.385) (2.131,0.419) (2.165,0.448) (2.198,0.472) (2.231,0.490) (2.264,0.503) (2.298,0.510) (2.331,0.512) (2.364,0.508) (2.398,0.499) (2.431,0.484) (2.464,0.464) (2.498,0.439) (2.531,0.408) (2.564,0.372) (2.597,0.330) (2.631,0.283) (2.664,0.230) (2.697,0.172) (2.731,0.109) (2.764,0.040) (2.797,0.062) (2.831,0.112) (2.864,0.157) (2.897,0.196) (2.930,0.230) (2.964,0.259) (2.997,0.282)};
\addplot[BrickRed, only marks, mark=o, mark size=1.1pt] coordinates {(0.000,1.338) (0.067,1.327) (0.133,1.295) (0.200,1.240) (0.267,1.163) (0.333,1.062) (0.400,0.942) (0.467,0.800) (0.533,0.668) (0.600,0.468) (0.667,0.249) (0.733,0.067) (0.800,0.210) (0.867,0.343) (0.933,0.469) (1.000,0.596) (1.067,0.681) (1.133,0.741) (1.200,0.781) (1.267,0.801) (1.333,0.803) (1.400,0.785) (1.467,0.754) (1.533,0.696) (1.600,0.617) (1.667,0.511) (1.733,0.376) (1.800,0.232) (1.867,0.085) (1.933,0.137) (2.000,0.262) (2.067,0.345) (2.133,0.420) (2.200,0.470) (2.267,0.503) (2.333,0.513) (2.400,0.498) (2.467,0.461) (2.533,0.408) (2.600,0.330) (2.667,0.229) (2.733,0.113) (2.800,0.082) (2.867,0.162) (2.933,0.233) (3.000,0.281)};

\legend{faithful: simulated, faithful: recovered, gravity halved: simulated, gravity halved: recovered}
\end{axis}
\end{tikzpicture}
\caption{\textbf{One controlled scene} (a golf ball bouncing on a tiled floor, test template). Lines: simulated trajectories of the faithful clip and of a clip re-simulated with gravity scaled by $0.5$; circles: trajectories recovered from the two rendered videos (the second with a moving camera), placed in metric units with the known scale. Scored without the scale anchor, the faithful clip gets $\metric=\exFaithfulTpa$ and the violated one $\exLawTpa$ ($\sshape$ \exLawGeo, $\slaw$ \exLawLaw, $\sdyn$ \exLawDyn, $\stime$ \exLawEvt).}
\label{fig:example}
\end{figure}

\noindent\textbf{Trajectory sources.} Each clip is scored twice: from the simulator's own projected trajectory of the (possibly violated) motion, which we call \emph{oracle}, and from the trajectory \emph{recovered} from the rendered video by the pipeline of \cref{sec:recover}. The first isolates the metric; the difference between the two isolates perception. \Cref{fig:example} shows one scene.

\noindent\textbf{Statistics.} We report Spearman $\rho$ and Kendall $\tau$ against the injected severity, the ROC-AUC of violated versus faithful clips, and, at the frozen thresholds, the fractions of faithful and violated clips flagged (FPR, TPR) and $J=\mathrm{TPR}-\mathrm{FPR}$~\cite{youden}. Confidence intervals are 95\% percentile intervals from 1{,}000 bootstrap resamples of scenes, so the 14 clips of a scene stay together. Untracked clips are kept: their sub-scores are zero, so they count as flagged.

\subsection{Lawful Motion and Law Violations on Simulated Trajectories}
\label{sec:exp-protocol}

\begin{table}[t]
\centering
\caption{\textbf{The frozen thresholds on simulated trajectories of the test templates.} \emph{Lawful}: independent lawful completions flagged (false rejections). \emph{Law violation}: fraction of clips flagged when one law constant is mis-scaled by severity $\delta$ (20 per cell). \emph{Claim}: whether law-violation detection is claimed for the regime; the three exclusions were fixed before any generated clip was scored.}
\label{tab:protocol}
\setlength{\tabcolsep}{4pt}
\resizebox{\columnwidth}{!}{%
\begin{tabular}{l c ccc c}
\toprule
 & \textbf{Lawful} & \multicolumn{3}{c}{\textbf{Law violation flagged}} & \\
\cmidrule(lr){3-5}
\textbf{Regime} & \textbf{flagged} & $\delta{=}0.15$ & $0.3$ & $0.5$ & \textbf{Claim} \\
\midrule
Drop & 0/50 & 0.00 & 0.20 & 0.75 & yes \\
Launch off an edge & 0/50 & 0.00 & 0.20 & 0.65 & yes \\
Bouncing & 0/50 & 0.00 & 0.35 & 0.70 & yes \\
Incline, frictionless & 0/50 & 0.00 & 0.00 & 0.80 & yes \\
Incline, friction & 0/50 & 0.00 & 0.00 & 0.55 & yes \\
Incline, rolling & 0/50 & 0.00 & 0.00 & 0.55 & yes \\
Rotation, uniform & 4/50 & 0.25 & 0.70 & 1.00 & yes \\
Rotation, spin-up & 0/50 & 0.00 & 0.10 & 0.35 & no \\
Pendulum & 0/50 & 0.80 & 1.00 & 1.00 & yes \\
Pendulum, damped & 0/50 & 0.60 & 0.95 & 1.00 & yes \\
Spring, horizontal & 0/50 & 0.00 & 0.90 & 1.00 & yes \\
Spring, vertical & 0/50 & 0.00 & 0.65 & 1.00 & yes \\
Collision, elastic & 0/50 & 0.00 & 0.05 & 0.80 & yes \\
Collision, inelastic & 0/50 & 1.00 & 1.00 & 1.00 & yes \\
Collision, heavy on light & 0/50 & 0.15 & 0.30 & 0.50 & yes \\
Stack, short & 1/50 & 0.00 & 0.25 & 0.45 & no \\
Stack, tall & 0/50 & 0.05 & 0.15 & 0.50 & no \\
Buoyancy, floating & 0/50 & 0.05 & 0.15 & 0.45 & yes \\
Buoyancy, near-neutral & 0/50 & 1.00 & 1.00 & 1.00 & yes \\
\bottomrule
\end{tabular}}
\end{table}

The first requirement of a detector is that it leaves lawful motion alone. For every regime we draw 50 lawful completions of the test templates that are independent of the reference bank (new parameters from the admissible box, including its corners; a random admissible viewpoint; half a pixel of tracking noise; a held start of up to half a second) and score their simulated trajectories. The frozen thresholds flag \gateLawfulRejected{} of \gateLawfulTotal{} (\cref{tab:protocol}). Four of them are uniform rotations, all on the event axis, which is compatible with the 5\% design rate (one-sided binomial test, $p=0.24$); the remaining one is a short stack.

The same table gives the fraction of law violations flagged when a single law constant is mis-scaled. It follows the identifiability analysis of \cref{sec:ident} closely. Where the violated constant changes a period, an amplitude ratio, or a settling behaviour (pendulums, near-neutral buoyancy, inelastic collisions), most violations of 15\% are flagged. Springs need 30\%, and uniform rotation lies in between. Where the constant is a gravity that an unanchored view can trade against apparent size (drops, launches, ramps), or a restitution that barely moves an elastic exchange, violations are flagged only at 50\%, and unevenly. Averaged over the \gateClaimed{} regimes for which we claim law detection, the flagged fractions are \gateLawDetLow, \gateLawDetMid, and \gateLawDetHigh{} at $\delta=0.15$, $0.3$, and $0.5$. Stacks and spin-ups are excluded from the claim (\cref{sec:app-metric}). We regard this table as the honest specification of what an unanchored, text-only reference can and cannot detect.

\subsection{Recovering Trajectories from Rendered Video}
\label{sec:exp-perception}

\begin{table}[t]
\centering
\caption{\textbf{Trajectory recovery on the \valN{} rendered clips}, per tracked body, against the known trajectory. \emph{Lost}: bodies with no usable track. \emph{Med.}, \emph{P90}: median and 90th-percentile position error in \% of the motion extent, over bodies that were tracked.}
\label{tab:perception}
\setlength{\tabcolsep}{4pt}
\resizebox{\columnwidth}{!}{%
\begin{tabular}{l ccc ccc}
\toprule
 & \multicolumn{3}{c}{\textbf{Static camera}} & \multicolumn{3}{c}{\textbf{Moving camera}} \\
\cmidrule(lr){2-4}\cmidrule(lr){5-7}
\textbf{Family} & Lost & Med. & P90 & Lost & Med. & P90 \\
\midrule
Free fall & 0/62 & 0.38 & 1.2 & 0/64 & 0.88 & 23.9 \\
Incline & 0/62 & 0.06 & 0.3 & 0/64 & 0.24 & 8.2 \\
Rotation & 0/41 & 0.70 & 1.5 & 0/43 & 0.59 & 1.2 \\
Pendulum & 0/47 & 3.91 & 8.8 & 0/37 & 3.17 & 5.3 \\
Spring--mass & 0/50 & 2.26 & 11.7 & 0/34 & 2.65 & 32.8 \\
Collision & 44/140 & 1.65 & 17.6 & 29/112 & 0.51 & 15.2 \\
Stacking & 1/45 & 1.90 & 5.7 & 0/39 & 2.60 & 9.3 \\
Buoyancy & 1/44 & 1.18 & 4.0 & 2/40 & 0.77 & 2.6 \\
\midrule
All & 46/491 & 0.93 & 6.4 & 31/433 & 0.95 & 15.6 \\
\bottomrule
\end{tabular}}
\end{table}

The controlled clips have known trajectories, so recovery error can be measured directly: for every body we compare the recovered track with the projected truth, after removing a constant offset, in units of the motion's extent. The acceptance criterion, fixed in advance, is a median error below 2\% and at most 10\% of bodies lost, separately for static and moving cameras. Both conditions meet it (\cref{tab:perception}): the median error is \percStaticMedian\% with \percStaticLostPct\% lost for a static camera, and \percMovingMedian\% with \percMovingLostPct\% lost for a moving one. The static-camera loss is close to the limit.

The aggregate hides one specific failure. Of the \percAllLost{} lost bodies, \percCollSecondLost{} are the \emph{second} body of a collision, which is lost in \percCollSecondLostPct\% of collision clips, while the first body is lost in \percCollFirstLost{} of \percCollFirstN. In the single-body families \percSingleLost{} of \percSingleN{} bodies are lost (\percSingleLostPct\%). The second body is at rest until struck and often moves only briefly, so the motion-grouping step finds one rigid group instead of two. Since a collision cannot be scored without both bodies, this caps the coverage of the collision family and must be reported with every collision result. Among tracked bodies, the 90th-percentile error is several times the median, most visibly for springs and falls under a moving camera, which matters below.

\subsection{End-to-End Validation Against Injected Violations}
\label{sec:exp-validation}

\begin{table}[t]
\centering
\caption{\textbf{Ranking known physical error} on the \valN{} controlled clips: Spearman $\rho$ and Kendall $\tau$ against the injected severity, and ROC-AUC for violated versus faithful clips, with 95\% intervals from a bootstrap over scenes. \emph{Oracle}: the metric applied to the simulator's own projected trajectory of each clip. Bottom: variants of the metric on recovered trajectories. Untracked clips score zero.}
\label{tab:validation}
\setlength{\tabcolsep}{3pt}
\resizebox{\columnwidth}{!}{%
\begin{tabular}{l c c c c}
\toprule
\textbf{Evaluator} & $n$ & $\rho\uparrow$ & $\tau\uparrow$ & \textbf{AUC}$\uparrow$ \\
\midrule
Oracle trajectories & 798 & 0.65 {\scriptsize[0.63, 0.67]} & 0.45 & 1.00 {\scriptsize[1.00, 1.00]} \\
\metric{} & 798 & 0.38 {\scriptsize[0.31, 0.44]} & 0.25 & 0.75 {\scriptsize[0.69, 0.81]} \\
\metric{}, scale-anchored & 798 & 0.36 {\scriptsize[0.29, 0.43]} & 0.24 & 0.75 {\scriptsize[0.69, 0.81]} \\
\midrule
\sshape{} only & 798 & 0.35 {\scriptsize[0.29, 0.41]} & 0.23 & 0.74 {\scriptsize[0.69, 0.80]} \\
\slaw{} only & 798 & 0.24 {\scriptsize[0.18, 0.30]} & 0.16 & 0.65 {\scriptsize[0.61, 0.70]} \\
single reference ($|\mathcal A|=1$) & 798 & 0.39 {\scriptsize[0.33, 0.46]} & 0.26 & 0.78 {\scriptsize[0.72, 0.83]} \\
anisotropic registration & 672 & 0.42 {\scriptsize[0.36, 0.47]} & 0.28 & 0.78 {\scriptsize[0.74, 0.84]} \\
free time rate & 672 & 0.35 {\scriptsize[0.28, 0.41]} & 0.23 & 0.74 {\scriptsize[0.68, 0.81]} \\
no registration (centering only) & 672 & 0.36 {\scriptsize[0.29, 0.41]} & 0.24 & 0.76 {\scriptsize[0.72, 0.80]} \\
\bottomrule
\end{tabular}}
\end{table}

\begin{table}[t]
\centering
\caption{\textbf{Detection at the frozen thresholds} on the \valN{} controlled clips. FPR: faithful clips flagged; TPR: violated clips flagged; $J=\mathrm{TPR}-\mathrm{FPR}$ with a 95\% bootstrap interval over scenes; last four columns: TPR by injected violation type. Thresholds were fixed on development templates and simulated trajectories.}
\label{tab:detection}
\setlength{\tabcolsep}{3pt}
\resizebox{\columnwidth}{!}{%
\begin{tabular}{l cc c cccc}
\toprule
\textbf{Trajectories} & FPR$\downarrow$ & TPR$\uparrow$ & $J\uparrow$ & Law & Geo. & Kin. & Time \\
\midrule
Oracle trajectories & 0.00 & 0.64 & 0.64 {\scriptsize[0.59, 0.68]} & 0.44 & 0.64 & 0.68 & 0.80 \\
\metric{} (recovered) & 0.33 & 0.75 & 0.41 {\scriptsize[0.32, 0.52]} & 0.62 & 0.73 & 0.81 & 0.83 \\
\metric{}, scale-anchored & 0.41 & 0.89 & 0.47 {\scriptsize[0.38, 0.57]} & 0.86 & 0.82 & 0.90 & 0.96 \\
\bottomrule
\end{tabular}}
\end{table}

\noindent\textbf{Ranking.} \Cref{tab:validation} scores each clip and compares the scores with the injected ground truth. On oracle trajectories \metric{} separates violated from faithful clips perfectly (AUC \valAucOracle) and follows the injected severity with $\rho=\valRhoOracle$; faithful clips score close to one (median \tpaOracleMedianZero) and the median falls to \tpaOracleMedianLow, \tpaOracleMedianMid, and \tpaOracleMedianHigh{} at the three severities. On recovered trajectories the AUC is \valAucMain{} $[\valAucLoMain,\valAucHiMain]$ and $\rho=\valRhoMain$ $[\valRhoLoMain,\valRhoHiMain]$; the faithful median drops to \tpaMedianZero. Restricting to the \valTracked{} tracked clips raises the AUC only to \valAucMainTr{} (\cref{tab:validation-tracked}), so the loss is not explained by untracked clips alone: tracking error on clips that \emph{are} tracked accounts for most of it. Fixing the metric scale does not help ranking here (AUC \valAucAnch).

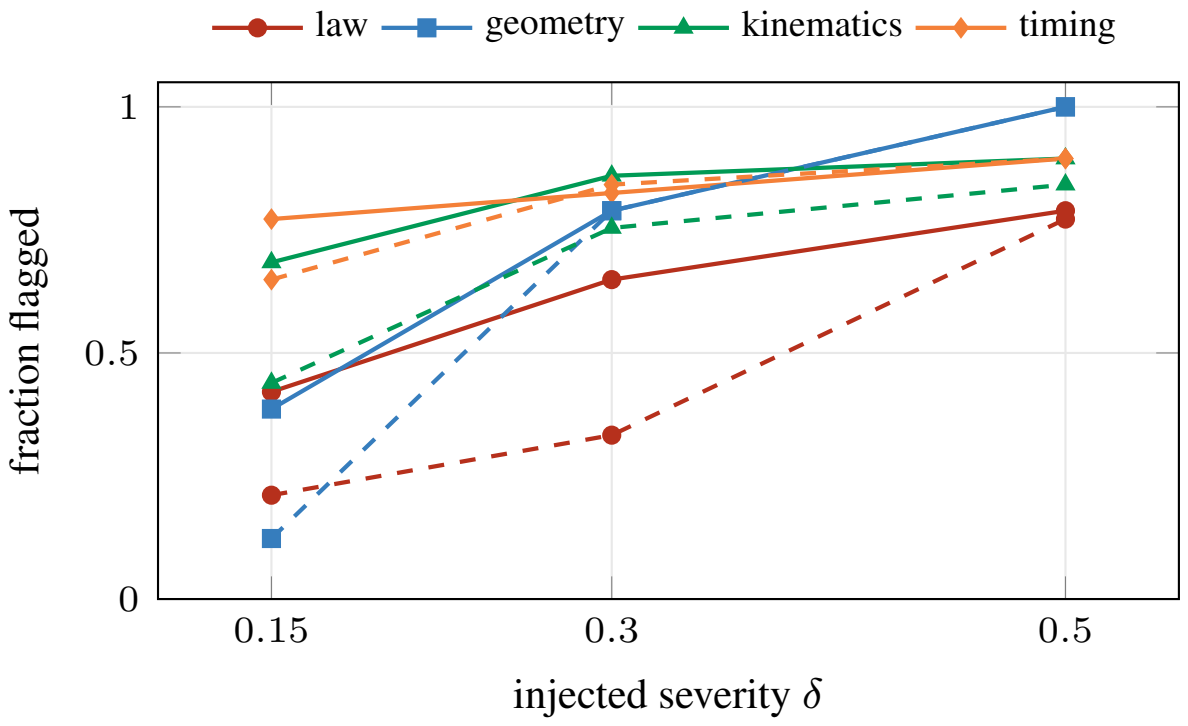
\begin{figure}[t]
\centering
\begin{tikzpicture}
\begin{axis}[
  width=\columnwidth, height=5.0cm,
  xlabel={injected severity $\delta$}, ylabel={fraction flagged},
  xmin=0.1, xmax=0.55, ymin=0, ymax=1.05, xtick={0.15,0.3,0.5},
  label style={font=\footnotesize}, tick label style={font=\scriptsize},
  legend style={font=\scriptsize, at={(0.5,1.03)}, anchor=south, legend columns=4, draw=none},
  grid=both, grid style={gray!18},
]

\addplot[BrickRed, solid, thick, mark=*, mark size=1.4pt, mark options={solid}] coordinates {(0.15,0.421) (0.3,0.649) (0.5,0.789)};
\addplot[cvprblue, solid, thick, mark=square*, mark size=1.4pt, mark options={solid}] coordinates {(0.15,0.386) (0.3,0.789) (0.5,1.000)};
\addplot[ForestGreen, solid, thick, mark=triangle*, mark size=1.4pt, mark options={solid}] coordinates {(0.15,0.684) (0.3,0.860) (0.5,0.895)};
\addplot[Orange, solid, thick, mark=diamond*, mark size=1.4pt, mark options={solid}] coordinates {(0.15,0.772) (0.3,0.825) (0.5,0.895)};

\legend{law, geometry, kinematics, timing}

\addplot[BrickRed, dashed, thick, mark=*, mark size=1.4pt, mark options={solid}] coordinates {(0.15,0.211) (0.3,0.333) (0.5,0.772)};
\addplot[cvprblue, dashed, thick, mark=square*, mark size=1.4pt, mark options={solid}] coordinates {(0.15,0.123) (0.3,0.789) (0.5,1.000)};
\addplot[ForestGreen, dashed, thick, mark=triangle*, mark size=1.4pt, mark options={solid}] coordinates {(0.15,0.439) (0.3,0.754) (0.5,0.842)};
\addplot[Orange, dashed, thick, mark=diamond*, mark size=1.4pt, mark options={solid}] coordinates {(0.15,0.649) (0.3,0.842) (0.5,0.895)};

\end{axis}
\end{tikzpicture}
\caption{\textbf{Detection by violation type and severity} at the frozen thresholds on the controlled clips. Solid: recovered trajectories; dashed: the simulator's trajectories.}
\label{fig:severity}
\end{figure}

\noindent\textbf{Detection.} \Cref{tab:detection} applies the frozen thresholds. On oracle trajectories none of the \detFaithfulOracle{} faithful clips is flagged and \detTprOracle{} of the violated ones are, $J=\detJOracle$ $[\detJLoOracle,\detJHiOracle]$. Detection depends on type and size (\cref{fig:severity}): a bent path is flagged in \sevOracleGeoLow{} of clips at $\delta=0.15$ and in all of them at $0.5$; a mis-scaled law constant in \sevOracleLawLow{} and \sevOracleLawHigh, the pattern \cref{tab:protocol} predicts; timing violations are the easiest (\tprOracleTim{} overall). On recovered trajectories \detTprMain{} of violated clips are flagged, but so are \detFpMain{} of the \detFaithfulMain{} faithful ones (FPR \detFprMain), giving $J=\detJMain$ $[\detJLoMain,\detJHiMain]$. The thresholds were chosen on simulated trajectories with half a pixel of noise, where at most \devWorstFrr\% of lawful completions are flagged; tracked trajectories are noisier than that, and the rule is not calibrated for them. Of the \detFpMain{} false positives, \fpUntracked{} are untracked clips (collisions whose second body was lost) and \fpTracked{} are tracked clips, in which the geometry axis fired \fpAxisGeo{} times, the law axis \fpAxisLaw, the kinematic axis \fpAxisDyn, and the event axis \fpAxisEvt. They are not uniform over families (\cref{tab:family}): \famFpStack{} of \famFaithfulStack{} faithful stack clips are flagged, against at most a third in every other single-body family. We have not isolated the cause for stacks; one candidate is that their rendered clips play 2\% fast against the reference (\cref{sec:app-sim}), which a frozen time rate rightly refuses to absorb. The higher TPR on recovered trajectories is therefore not a gain; it comes with the same noise. Anchoring the scale raises both rates (TPR \detTprAnch, FPR \detFprAnch).

\begin{table}[t]
\centering
\caption{\textbf{Onset and failure type on flagged violations.} \emph{Flag.}: violated clips flagged; \emph{Onset}: share of those with a reported onset, and the median and mean absolute onset error in seconds; \emph{Type}: accuracy of the attributed violation type on flagged violations, and over all violations (an unflagged violation counts as wrong).}
\label{tab:onset}
\setlength{\tabcolsep}{3pt}
\resizebox{\columnwidth}{!}{%
\begin{tabular}{l c ccc cc}
\toprule
 & & \multicolumn{3}{c}{\textbf{Onset}} & \multicolumn{2}{c}{\textbf{Type acc.\ (\%)}} \\
\cmidrule(lr){3-5}\cmidrule(lr){6-7}
\textbf{Trajectories} & Flag. & \% & Med. & Mean & flagged & all \\
\midrule
Oracle trajectories & 436 & 81 & 0.23 & 0.37 & 53 & 34 \\
\metric{} (recovered) & 511 & 78 & 0.23 & 0.39 & 40 & 30 \\
\metric{}, scale-anchored & 606 & 82 & 0.23 & 0.42 & 44 & 39 \\
\bottomrule
\end{tabular}}
\end{table}

\noindent\textbf{Onset and type.} For flagged violations, an onset is reported in about four of five cases and its median error is \onsetMedianMain\,s (mean \onsetMeanMain\,s), the same with oracle trajectories (\cref{tab:onset}); the onset rule, not perception, sets this accuracy. Type attribution is weak: the deficit pattern names the injected type for \typeAccOracle\% of flagged violations with oracle trajectories and \typeAccMain\% with recovered ones, against a chance level of 25\%, with many clips attributed to the kinematic type (\cref{tab:confusion}). A geometric or law violation also changes speeds and event times, and a nearest-pattern rule does not separate these overlapping signatures well. We report the attribution as an open problem of the current diagnosis, not as a result.

\noindent\textbf{Registration variants.} 
\begin{table}[t]
\centering
\caption{\textbf{Registration variants} on the \ablN{} single-body controlled clips, recovered trajectories: ROC-AUC of violated versus faithful clips overall (95\% bootstrap interval over scenes) and per injected violation type.}
\label{tab:ablation}
\setlength{\tabcolsep}{3pt}
\resizebox{\columnwidth}{!}{%
\begin{tabular}{l c cccc}
\toprule
\textbf{Variant} & \textbf{AUC} & Law & Geo. & Kin. & Time \\
\midrule
Oracle trajectories & 1.00 {\scriptsize[1.00, 1.00]} & 1.00 & 1.00 & 1.00 & 1.00 \\
\midrule
\metric{} (similarity, frozen rate) & 0.77 {\scriptsize[0.72, 0.83]} & 0.74 & 0.71 & 0.81 & 0.83 \\
single reference ($|\mathcal A|=1$) & 0.80 {\scriptsize[0.74, 0.86]} & 0.81 & 0.72 & 0.84 & 0.85 \\
anisotropic registration & 0.78 {\scriptsize[0.74, 0.84]} & 0.77 & 0.66 & 0.84 & 0.88 \\
free time rate & 0.74 {\scriptsize[0.68, 0.81]} & 0.63 & 0.73 & 0.80 & 0.81 \\
no registration (centering only) & 0.76 {\scriptsize[0.72, 0.80]} & 0.79 & 0.55 & 0.91 & 0.79 \\
\bottomrule
\end{tabular}}
\end{table}

\Cref{tab:ablation} compares registration choices on the \ablN{} single-body clips, where all variants are defined. The overall AUCs have overlapping intervals, but the per-type columns show what each freedom costs. Freeing the time rate lowers the separation of law violations from \ablLawMain{} to \ablLawFree, as \cref{sec:ident} predicts: a retimed clip can absorb a wrong constant. Allowing an anisotropic stretch lowers the separation of geometric violations from \ablGeoMain{} to \ablGeoAniso, and no registration at all lowers it to \ablGeoNoreg. A single reference separates slightly better than the admissible search (\ablAucSingle{} against \ablAucMain): the controlled clips are rendered from the scenario itself, so the search can only explain away part of a violation. That is the price of accepting lawful variation, whose benefit is measured in \cref{sec:exp-protocol}, not here.

\subsection{Generator Evaluation: Protocol and Measured Cost}
\label{sec:exp-generators}

\begin{table}[t]
\centering
\caption{\textbf{Cost of generating one clip} with open models at their model-card settings on a single A100 (80\,GB), from the admission pilots (four scenarios, T2V and TI2V). \emph{Min.}: minutes for the slowest clip (for Kandinsky the second clip; the first, which includes compilation, took 72.8). The pre-specified admission limit is 20 minutes per clip. No physics score was computed on these clips.}
\label{tab:pilot}
\setlength{\tabcolsep}{3pt}
\resizebox{\columnwidth}{!}{%
\begin{tabular}{l c c c c c c c l}
\toprule
\textbf{Model} & \textbf{Size} & \textbf{Resolution} & \textbf{Frames@fps} & \textbf{Steps} & \textbf{Clips} & \textbf{Min.} & \textbf{GB} & \textbf{Outcome} \\
\midrule
Wan2.2-A14B~\cite{wan22} & 14B & 832$\times$480 & 81@16 & 40 & 8/8 & 13.7 & 30.5 & admitted \\
CogVideoX1.5-5B~\cite{cogvideox} & 5B & 1360$\times$768 & 81@16 & 50 & 8/8 & 15.9 & 17.7 & admitted \\
SkyReels-V2-14B~\cite{skyreelsv2} & 14B & 960$\times$544 & 97@24 & 50 & 4/8 & 32.0 & 32.2 & too slow \\
HunyuanVideo-1.5~\cite{hunyuanvideo15} & 8.3B & 480p & 121@24 & 50 & 8/8 & 36.0 & 33.7 & too slow \\
Kandinsky-5.0-Pro~\cite{kandinsky5} & 19B & 1024$\times$768 & 121@24 & 50 & 2/8 & 50.4 & 50.4 & too slow \\
\bottomrule
\end{tabular}}
\end{table}

The generator study is specified but not yet run, and we report no model scores. Its design was fixed together with the protocol.
\emph{Models.} One flagship open-weight model per vendor, generated locally at the settings of its model card, with prompt rewriting off and fixed seeds. A model is admitted on criteria that do not involve any physics score: it runs on a single A100, takes at most 20 minutes per clip, produces at least 2\,s at 8\,fps or more, and its license permits academic use.
\emph{Clips per model.} All \nScn{} scenarios in T2V with the Action phrasing; two scenarios per regime in TI2V and with the other two phrasings; the \nAnti{} counterfactual scenarios; and a second seed of the \nScn{} T2V clips: 400 clips per model.
\emph{Analysis.} Per model, family, and axis, the fraction of clips flagged with bootstrap intervals over scenarios, reported both over all clips, with untracked clips shown separately, and over the subset every model completed; paired comparisons between models and between T2V and TI2V; and rank stability across seeds.

The admission pilots (four scenarios in T2V and TI2V per model) measure what this costs (\cref{tab:pilot}). At model-card settings, two of five models stay under the time limit, at 14 to 16 minutes per five-second clip; three take 32 to 50 minutes. Two further models, LTX-2.5~\cite{ltx2} and Cosmos-Predict2.5~\cite{cosmospredict25}, were not piloted because their weights are gated and access had not been granted. Generating the 400 clips of one admitted model therefore takes roughly 90 to 110 GPU-hours on this hardware, and tracking them about seven more, which is why the study proceeds one model at a time. Whether the slower models enter with faster settings, or their vendors' smaller models as the pre-specified fallbacks, will be decided and recorded before any of their clips is scored.

\subsection{Planned Comparisons}
\label{sec:exp-roadmap}
Beyond the generator study, the following are planned on the existing protocol and will be added to later versions: (i) learned quality metrics (CLIPScore~\cite{clipscore}, VBench motion smoothness~\cite{vbench}, VideoScore2~\cite{videoscore2}, the VideoPhy-2 evaluator~\cite{videophy2}) and MLLM critics on the same \valN{} controlled clips, each at an operating point fixed before the test clips; (ii) recovery without camera compensation and with mask-based refinement~\cite{sam2}, which require re-tracking; (iii) noise-aware thresholds, chosen on development templates with tracked rather than simulated trajectories; (iv) a check on real recordings with measured scale and a documented capture clock~\cite{physicsiq,tragoudaras2025morpheus}; and (v) sensitivity to the size of the admissible bank.

\section{Conclusion}
\label{sec:conclusion}
\bench{} measures physical realism against a simulated answer rather than an opinion. Authoring each scenario in a simulator certifies that the request is realizable and yields the admissible trajectories its prompt permits, so text-only generation can be compared with a physical reference; registering recovered trajectories at a frozen time rate keeps law constants identifiable; and one comparison returns geometry, law, kinematic, and timing errors with the onset and type of a violation. The protocol was frozen before any generated clip was scored, and this version reports its validation on held-out templates: lawful completions are accepted, the recovery of trajectories from rendered video is accurate for single bodies, and injected violations are ranked and detected end to end, with a measured loss between exact and recovered trajectories that identifies perception, not the metric's definition, as the current limit.

\noindent\textbf{Limitations.}
(i) \emph{No generator results yet.} This version validates the instrument; it makes no claim about any video model.
(ii) \emph{Perception.} Thresholds were chosen on simulated trajectories with half a pixel of noise. On rendered clips the tracker's errors lower sub-scores of faithful clips, and the false-positive rate at the frozen thresholds (\detFprMain) is far above the 5\% they were designed for; faithful stack clips are flagged almost always (\cref{sec:exp-validation}). Type attribution is close to unusable (\typeAccMain\% against a chance level of 25\%). The second body of a two-body collision is lost in \percCollSecondLostPct\% of clips, so collision results should be read with that coverage. Generated video will be harder to track than our renders.
(iii) \emph{Identifiability.} Without a scale anchor, a mis-scaled gravity in a fall or on a ramp, and the restitution of an elastic collision, are detected only at large severity, and law-violation detection is not claimed for toppling stacks and spin-ups (\cref{tab:protocol}).
(iv) \emph{Validation data.} The controlled clips are simple renders with a visible grid; the injected violations are four parametric types. Neither spans what generators produce, and no comparison with human judgment, learned metrics, or MLLM critics has been run yet.
(v) \emph{Scope.} \metric{} measures image-plane motion of one or two rigid bodies; depth is covered only through foreshortened views, and phenomena without a definite trajectory are out of scope. The simulated reference has not yet been checked against real recordings.

{
    \small
    \bibliographystyle{ieeenat_fullname}
    \bibliography{main}
}

\clearpage
\appendix

\section{Scenario Details}
\label{sec:app-sim}
\noindent\textbf{Regimes.} Free fall: a drop onto a soft floor (restitution set by the object), a roll off an edge, and repeated bouncing; incline: a frictionless slide, a frictional slide, and rolling down a ramp that ends at a stopper; rotation: uniform and spinning up; pendulum: undamped and damped; spring--mass: horizontal and vertical oscillators; collisions: elastic and inelastic equal-mass pairs and a heavy body striking a light one; stacks of offset blocks that topple; buoyancy: floating and near-neutral bodies dropped into water. Templates fix object-implied parameters (the restitution of a tennis ball versus a superball, the density of cork versus oak).

\noindent\textbf{Sampling rate.} References are sampled every 333 integration steps of $10^{-4}$\,s (30.03\,Hz). MuJoCo stacks use a 2\,ms step and are sampled every 17 steps (29.41\,Hz) while their controlled clips are written at 30\,fps. The rendered stack clips therefore play 2\% fast against their reference; the simulated-trajectory tests, which use the reference's own time stamps, do not contain this mismatch.

\noindent\textbf{Prompts.} Stated values are rounded (heights to 0.5\,m, angles to $5^\circ$, lengths to 0.1--0.2\,m); the rounding cell is the admissible band. For counterfactual scenarios the Consequence phrasing equals the Action phrasing, since the requested outcome is already part of it.

\noindent\textbf{Admissible search.} The bank holds the scenario and 15 uniform draws from its admissible box (deterministic per scenario), each at azimuths $0^\circ$, $35^\circ$, $55^\circ$ (horizontal foreshortening by the cosine) and mirrored. The refinement scans each free coordinate (box parameters, law parameters, azimuth in $[0^\circ,55^\circ]$) on 16 points followed by eight golden-section steps, for two passes, maximizing \metric{}.

\noindent\textbf{Counterfactual references.} Reverse gravity: $g\to-|g|$ over 0.8\,s; super-elastic bounce: restitution 1.15; anti-damped pendulum: damping coefficient $-0.25$; super-elastic collision: restitution 1.5 (for equal masses the striker rebounds while the struck body leaves faster than the striker arrived); uphill slide: the downhill motion reversed along the ramp.

\section{Metric Details}
\label{sec:app-metric}
\noindent\textbf{Perception parameters.} CoTracker3 (offline model) with backward tracking; grid margin 3\%; RANSAC homographies with 200 iterations and an inlier threshold of 1\% of the frame diagonal, requiring 12 shared tracks and 40\% inliers, otherwise chained through the previous frame; moving tracks need a 5--95 percentile amplitude above 3\% of the diagonal and visibility in 30\% of frames; rigid groups need at least three tracks; interior gaps of up to six frames are interpolated.

\noindent\textbf{Registration parameters.} A reference ``starts at rest'' when its initial speed is at most 5\% of its peak speed. Motion onset is the first displacement above 5\% of the travel (and above five times the track's own jitter), traced back while the speed exceeds 12\% of its maximum. The time shift is searched on a grid of at most 160 steps and refined on 41 points. Reflections are never fitted; a mirrored view is matched by a mirrored reference.

\noindent\textbf{Law read-outs.} Free fall: $g$ from a parabola fitted to the first flight arc when the scale is anchored or the motion is a launch; otherwise from the time of flight and the reference's drop height; bouncing adds the restitution from successive apex heights. Incline: acceleration from a quadratic fit of distance along the ramp (anchored) or from the time down the reference's ramp length. Rotation: period. Pendulum and spring: period and the ratio of late to early peak-to-peak amplitude, which exposes an oscillator that gains energy. Collisions: restitution from velocity fits in 0.15\,s windows before and after the first closest approach, and the relative momentum residual. Stacks: retained height of the tracked block. Buoyancy: settling depth relative to the deepest plunge, and the bobbing period. When no scale-free constant is identifiable (a bare unanchored fall), the residual of a constant-acceleration fit is used instead.

\noindent\textbf{Calibration.} Scales were fitted on 304 simulated scenes of the calibration templates (16 per regime) with tracking jitter of 1\% of the extent: each violation type is injected at severity $0.3$ and $\sigma$ is set so that the median injected clip scores $0.5$ on its own axis (\cref{tab:sigma}). An injection its own axis scores $1$ is skipped; one it scores $0$ counts as an unbounded error rather than being dropped. The kinematic axis has no scale. Two medians remain far from $0.5$ and are reported as is: under the timing injection the median event-axis score is $0.29$ for pendulums and above $0.99$ for collisions, whose only event, the struck body starting to move, is barely displaced by a pause. The same scenes provide the per-family failure-type patterns.

\begin{table}[t]
\centering
\caption{\textbf{Calibrated scales} per family, fitted on the calibration templates.}
\label{tab:sigma}
\setlength{\tabcolsep}{5pt}
\resizebox{0.8\columnwidth}{!}{%
\begin{tabular}{l ccc}
\toprule
\textbf{Family} & $\sigma_{\mathrm{geo}}$ & $\sigma_{\mathrm{law}}$ & $\sigma_t$ (s) \\
\midrule
Free fall & 0.054 & 0.353 & 0.123 \\
Incline & 0.050 & 0.417 & 0.130 \\
Rotation & 0.049 & 0.181 & 0.068 \\
Pendulum & 0.059 & 0.128 & 0.357 \\
Spring--mass & 0.059 & 0.107 & 0.096 \\
Collision & 0.043 & 0.918 & 0.048 \\
Stacking & 0.043 & 0.056 & 0.093 \\
Buoyancy & 0.055 & 0.698 & 0.641 \\
\bottomrule
\end{tabular}}
\end{table}

\noindent\textbf{Detection thresholds.} The search maximizes, over a $0.05$ grid, the mean detection over (regime, violation type, severity) cells of the development templates (law violations only in regimes where law detection is claimed), subject to at most 5\% of the 50 development lawful completions of every regime being flagged; the worst development regime has \devWorstFrr\%. Development detection by type: law \devPowerLaw, geometry \devPowerGeo, kinematics \devPowerKin, timing \devPowerTim. Lawful completions are independent draws from the admissible box, including its corners, viewed from a random admissible camera with $0.5$\,px tracking noise and a held start of up to $0.5$\,s. Steered by law violations alone, the search left the kinematic threshold at zero, so all four violation types take part.

\noindent\textbf{Exclusions.} Law-violation detection is not claimed for toppling stacks (short and tall) and for spin-ups: without a scale anchor their law violations are barely separable from lawful variation (ROC-AUC $0.54$--$0.72$ at severities $0.15$ and $0.3$ on the frozen protocol). Their other axes are scored as usual. The exclusions were decided on 2026-10-09, before any generated clip existed.

\noindent\textbf{Identifiability tests.} The released tests check that a free time rate re-absorbs a wrong-gravity fall, that a wrong-gravity vertical fall registers perfectly under a free scale but is caught when the scale is anchored, and that without an anchor the stated height and the time of flight expose it.

\section{Controlled Clips}
\label{sec:app-controlled}
\noindent\textbf{Injections.} \emph{Law}: gravity (free fall, incline, pendulum, stacking) or fluid density (buoyancy) is multiplied by $\max(0.2,\,1\pm\delta)$ and the scene re-simulated; a spring gains energy through a negative damping of $-2\ln(1+\delta)/T$; a uniform rotation acquires an angular acceleration $\pm\delta\,\omega/T$ and a spin-up an angular jerk; a collision's restitution becomes $1+\delta$. \emph{Geometry}: the target's path is displaced by $\pm\tfrac12\delta D\sin(\pi t/T)$ along the normal to its principal axis. \emph{Kinematics}: $t\to T(t/T)^\gamma$ with $\gamma=(1+2\delta)^{\pm1}$. \emph{Timing}: a pause of $\tfrac12\delta$ of the remaining window at the time of peak acceleration, no earlier than the first visible motion, since an earlier pause is a delayed start that the free time origin rightly accepts.

\noindent\textbf{Rendering and labels.} Clips are $640\times360$ at 30\,fps with a 0.5\,m grid, lasting 1.2--4\,s. A moving camera eases through a zoom of up to $\pm15\%$ and a pan of up to 8\% of the frame width, starting from the identity. The graded label used for rank correlations is $5-4\min(1,\delta/0.5)$. The onset label is the first time the violated path departs from the faithful one by 5\% of the extent.

\noindent\textbf{The perception criterion.} The criterion of \cref{sec:exp-perception} (median error below 2\% and at most 10\% of bodies lost, for each camera condition) was fixed in advance. It was first met on a 48-clip stratified pilot. On an intermediate, order-dependent subset of 519 clips in which collisions were over-represented, the lost rate exceeded 10\%; the criterion, unchanged, was then evaluated on all \valN{} clips, which is what we report.

\section{Additional Results}
\label{sec:app-results}

\begin{table}[t]
\centering
\caption{\textbf{Detection by family} at the frozen thresholds. \emph{Untr.}: clips with no usable track of the target (for collisions, of either body). FP: faithful clips flagged; TPR: violated clips flagged.}
\label{tab:family}
\setlength{\tabcolsep}{4pt}
\resizebox{\columnwidth}{!}{%
\begin{tabular}{l c cc cc}
\toprule
 & & \multicolumn{2}{c}{\textbf{Oracle}} & \multicolumn{2}{c}{\textbf{Recovered}} \\
\cmidrule(lr){3-4}\cmidrule(lr){5-6}
\textbf{Family} & Untr. & FP & TPR & FP & TPR \\
\midrule
Free fall & 0/126 & 0/18 & 0.53 & 4/18 & 0.57 \\
Incline & 0/126 & 0/18 & 0.51 & 3/18 & 0.59 \\
Rotation & 0/84 & 0/12 & 0.54 & 1/12 & 0.57 \\
Pendulum & 0/84 & 0/12 & 0.90 & 2/12 & 0.93 \\
Spring--mass & 0/84 & 0/12 & 0.79 & 4/12 & 0.86 \\
Collision & 73/126 & 0/18 & 0.63 & 9/18 & 0.88 \\
Stacking & 1/84 & 0/12 & 0.62 & 11/12 & 0.81 \\
Buoyancy & 3/84 & 0/12 & 0.69 & 4/12 & 0.86 \\
\bottomrule
\end{tabular}}
\end{table}

\begin{table}[t]
\centering
\caption{\textbf{Ranking statistics on tracked clips only} (the \valTracked{} clips with a usable track); columns as in \cref{tab:validation}.}
\label{tab:validation-tracked}
\setlength{\tabcolsep}{3pt}
\resizebox{\columnwidth}{!}{%
\begin{tabular}{l c c c c}
\toprule
\textbf{Evaluator} & $n$ & $\rho\uparrow$ & $\tau\uparrow$ & \textbf{AUC}$\uparrow$ \\
\midrule
Oracle trajectories & 721 & 0.65 {\scriptsize[0.63, 0.68]} & 0.45 & 1.00 {\scriptsize[1.00, 1.00]} \\
\metric{} & 721 & 0.43 {\scriptsize[0.37, 0.49]} & 0.29 & 0.78 {\scriptsize[0.73, 0.83]} \\
\metric{}, scale-anchored & 721 & 0.41 {\scriptsize[0.33, 0.48]} & 0.27 & 0.78 {\scriptsize[0.71, 0.84]} \\
\midrule
\sshape{} only & 721 & 0.40 {\scriptsize[0.34, 0.45]} & 0.27 & 0.77 {\scriptsize[0.72, 0.82]} \\
\slaw{} only & 721 & 0.26 {\scriptsize[0.20, 0.33]} & 0.17 & 0.67 {\scriptsize[0.62, 0.71]} \\
single reference ($|\mathcal A|=1$) & 721 & 0.45 {\scriptsize[0.39, 0.51]} & 0.30 & 0.81 {\scriptsize[0.76, 0.86]} \\
anisotropic registration & 668 & 0.41 {\scriptsize[0.35, 0.47]} & 0.27 & 0.78 {\scriptsize[0.74, 0.83]} \\
free time rate & 668 & 0.34 {\scriptsize[0.27, 0.40]} & 0.23 & 0.74 {\scriptsize[0.68, 0.80]} \\
no registration (centering only) & 668 & 0.35 {\scriptsize[0.29, 0.41]} & 0.23 & 0.76 {\scriptsize[0.71, 0.80]} \\
\bottomrule
\end{tabular}}
\end{table}

\begin{table}[t]
\centering
\caption{\textbf{Attributed versus injected violation type} on flagged violations (recovered trajectories). Rows: injected; columns: attributed.}
\label{tab:confusion}
\setlength{\tabcolsep}{5pt}
\resizebox{0.9\columnwidth}{!}{%
\begin{tabular}{l c cccc}
\toprule
\textbf{Injected} & $n$ & Law & Geo. & Kin. & Time \\
\midrule
Law constant & 106 & 47 & 12 & 31 & 16 \\
Path geometry & 124 & 10 & 55 & 48 & 11 \\
Speed profile & 139 & 30 & 34 & 57 & 18 \\
Event timing & 142 & 35 & 21 & 41 & 45 \\
\bottomrule
\end{tabular}}
\end{table}

\begin{figure}[t]
\centering
\begin{tikzpicture}
\begin{axis}[
  width=\columnwidth, height=4.8cm,
  xlabel={injected severity $\delta$ (jittered)}, ylabel={\metric{}},
  xmin=-0.06, xmax=0.56, ymin=0, ymax=1.05, xtick={0,0.15,0.3,0.5},
  label style={font=\footnotesize}, tick label style={font=\scriptsize},
]

\addplot[only marks, mark=*, mark size=0.6pt, cvprblue, opacity=0.35] coordinates {
(0.308,0.870) (0.486,0.624) (0.272,0.820) (0.471,0.779) (0.169,0.791) (0.325,0.581) (0.506,0.688) (0.164,0.759)
(0.503,0.799) (0.176,0.716) (0.169,0.689) (0.270,0.639) (0.021,0.514) (-0.028,0.797) (0.014,0.886) (-0.019,0.889)
(0.172,0.886) (0.302,0.854) (0.288,0.000) (0.495,0.000) (0.272,0.676) (0.477,0.000) (0.510,0.827) (0.159,0.833)
(0.307,0.574) (0.493,0.519) (0.180,0.832) (0.329,0.839) (0.511,0.326) (0.159,0.569) (0.161,0.861) (0.293,0.852)
(-0.022,0.727) (0.013,0.840) (0.502,0.618) (0.139,0.596) (0.149,0.970) (0.323,0.876) (0.526,0.354) (0.141,0.661)
(0.154,0.000) (0.289,0.000) (0.306,0.576) (0.490,0.532) (0.143,0.917) (0.323,0.866) (0.284,0.722) (0.507,0.354)
(-0.025,0.935) (0.020,0.950) (0.517,0.816) (0.134,0.829) (0.523,0.471) (0.124,0.700) (0.290,0.541) (0.479,0.457)
(-0.003,0.948) (0.018,0.953) (0.134,0.876) (0.273,0.846) (0.144,0.635) (0.282,0.000) (0.275,0.499) (0.505,0.000)
(0.488,0.000) (0.160,0.680) (0.482,0.801) (0.177,0.847) (0.292,0.675) (0.476,0.289) (0.158,0.000) (0.326,0.000)
(-0.004,0.963) (0.027,0.920) (-0.000,0.858) (-0.004,0.731) (0.507,0.000) (0.180,0.734) (0.327,0.000) (0.498,0.630)
(0.165,0.906) (0.300,0.862) (0.302,0.000) (0.517,0.000) (0.145,0.803) (0.314,0.758) (0.513,0.480) (0.176,0.000)
(-0.023,0.927) (0.014,0.000) (0.526,0.812) (0.178,0.841) (0.121,0.000) (0.322,0.504) (0.529,0.000) (0.177,0.849)
(0.129,0.344) (0.328,0.000) (0.323,0.520) (0.519,0.000) (0.299,0.699) (0.484,0.350) (0.318,0.805) (0.525,0.657)
(0.136,0.884) (0.302,0.822) (0.297,0.591) (0.526,0.000) (0.272,0.000) (0.514,0.000) (0.507,0.515) (0.122,0.662)
(0.163,0.000) (0.271,0.911) (0.515,0.857) (0.151,0.000) (0.526,0.256) (0.124,0.686) (0.020,0.954) (-0.026,0.975)
(0.141,0.882) (0.296,0.000) (0.328,0.485) (0.504,0.000) (0.486,0.760) (0.135,0.512) (0.323,0.000) (0.484,0.000)
(0.127,0.000) (0.287,0.854) (0.505,0.833) (0.153,0.000) (0.519,0.785) (0.154,0.000) (0.287,0.742) (0.495,0.770)
(0.019,0.831) (0.008,0.913) (0.178,0.000) (0.292,0.000) (0.153,0.857) (0.306,0.804) (0.021,0.943) (-0.021,0.000)
(0.294,0.000) (0.525,0.000) (0.473,0.000) (0.169,0.000) (-0.005,0.000) (0.020,0.000) (0.471,0.000) (0.142,0.887)
(0.275,0.800) (0.509,0.000) (0.136,0.892) (0.312,0.000) (0.177,0.000) (0.278,0.000) (0.522,0.000) (0.124,0.717)
(0.143,0.000) (0.296,0.000) (0.499,0.000) (0.179,0.000) (0.317,0.000) (0.489,0.000) (0.286,0.803) (0.522,0.000)
(0.173,0.919) (0.301,0.823) (0.491,0.000) (0.180,0.656) (-0.011,0.943) (-0.019,0.952) (0.523,0.000) (0.169,0.000)
(0.310,0.000) (0.528,0.000) (0.026,0.000) (0.015,0.000) (0.172,0.000) (0.285,0.000) (0.128,0.607) (0.310,0.000)
(0.313,0.664) (0.480,0.751) (0.144,0.000) (0.325,0.000) (0.304,0.000) (0.505,0.000) (-0.018,0.000) (0.002,0.000)
(0.501,0.466) (0.125,0.000) (0.329,0.000) (0.504,0.543) (0.120,0.000) (0.316,0.000) (0.529,0.498) (0.155,0.000)
(0.289,0.000) (0.481,0.000) (0.510,0.000) (0.132,0.800) (0.505,0.000) (0.156,0.000) (0.328,0.000) (0.474,0.000)
(0.150,0.633) (0.315,0.000) (0.281,0.625) (0.493,0.574) (-0.026,0.949) (0.014,0.954) (0.125,0.910) (0.294,0.860)
(0.522,0.815) (0.148,0.570) (0.525,0.479) (0.166,0.743) (0.325,0.337) (0.478,0.538) (-0.026,0.925) (-0.026,0.972)
(0.172,0.286) (0.308,0.761) (0.150,0.893) (0.280,0.207) (0.510,0.818) (0.139,0.810) (0.163,0.865) (0.298,0.769)
(0.300,0.192) (0.517,0.202) (0.276,0.543) (0.505,0.609) (0.482,0.592) (0.168,0.194) (0.499,0.780) (0.179,0.731)
(-0.019,0.160) (0.028,0.971) (0.168,0.158) (0.299,0.873) (0.319,0.309) (0.506,0.580) (0.009,0.993) (0.025,0.997)
(0.124,0.933) (0.320,0.889) (0.143,0.994) (0.290,0.793) (0.330,0.554) (0.517,0.545) (0.499,0.851) (0.145,0.341)
(0.323,0.720) (0.475,0.453) (0.163,0.947) (0.317,0.797) (0.518,0.665) (0.139,0.728) (0.518,0.484) (0.134,0.978)
(0.292,0.873) (0.495,0.843) (0.002,0.991) (-0.023,0.992) (0.294,0.849) (0.470,0.834) (0.165,0.929) (0.321,0.891)
(0.478,0.845) (0.162,0.884) (0.519,0.567) (0.179,0.776) (0.321,0.941) (0.495,0.930) (0.179,0.989) (0.328,0.284)
(0.000,0.237) (0.015,0.994) (0.025,0.947) (-0.001,0.934) (0.172,0.893) (0.312,0.384) (0.138,0.935) (0.316,0.890)
(0.504,0.326) (0.126,0.867) (0.493,0.769) (0.124,0.868) (0.149,0.805) (0.296,0.883) (0.495,0.702) (0.155,0.700)
(0.277,0.796) (0.526,0.745) (0.311,0.646) (0.519,0.289) (0.324,0.788) (0.505,0.678) (0.122,0.845) (0.313,0.240)
(0.004,0.262) (0.020,0.980) (0.502,0.294) (0.169,0.870) (0.330,0.733) (0.491,0.415) (0.130,0.889) (0.294,0.688)
(0.515,0.347) (0.146,0.936) (0.305,0.449) (0.478,0.758) (0.164,0.933) (0.287,0.949) (0.481,0.926) (0.172,0.451)
(0.304,0.724) (0.499,0.666) (0.024,0.397) (-0.025,0.971) (0.162,0.676) (0.290,0.568) (0.281,0.215) (0.510,0.896)
(0.492,0.399) (0.140,0.947) (0.177,0.979) (0.282,0.426) (0.301,0.211) (0.471,0.321) (0.480,0.724) (0.173,0.870)
(0.017,0.640) (0.003,0.997) (0.133,0.924) (0.303,0.881) (0.471,0.840) (0.163,0.902) (0.313,0.322) (0.509,0.270)
(0.507,0.773) (0.124,0.776) (0.285,0.659) (0.504,0.610) (0.144,0.997) (0.330,0.462) (0.025,0.993) (-0.021,0.997)
(0.155,0.926) (0.312,0.885) (0.478,0.844) (0.139,0.241) (0.313,0.243) (0.524,0.294) (0.141,0.987) (0.284,0.845)
(0.519,0.576) (0.155,0.658) (0.299,0.566) (0.485,0.512) (0.124,0.926) (0.271,0.889) (0.005,0.994) (-0.019,0.997)
(0.329,0.546) (0.476,0.840) (0.497,0.836) (0.144,0.943) (0.134,0.977) (0.315,0.827) (0.009,0.398) (0.014,0.995)
(0.275,0.965) (0.491,0.949) (0.151,0.930) (0.296,0.879) (0.472,0.885) (0.132,0.730) (0.327,0.646) (0.480,0.603)
(0.521,0.846) (0.169,0.850) (0.143,0.995) (0.298,0.275) (0.519,0.812) (0.161,0.771) (0.320,0.649) (0.515,0.609)
(0.011,0.992) (0.025,0.996) (0.319,0.435) (0.481,0.935) (0.165,0.936) (0.275,0.889) (0.496,0.834) (0.144,0.978)
(0.132,0.995) (0.326,0.381) (0.476,0.694) (0.120,0.719) (0.289,0.625) (0.529,0.572) (-0.014,0.985) (0.020,0.997)
(0.130,0.936) (0.305,0.887) (0.528,0.835) (0.163,0.978) (0.029,0.994) (0.004,0.997) (0.329,0.892) (0.520,0.269)
(0.167,0.994) (0.323,0.803) (0.158,0.927) (0.291,0.877) (0.502,0.709) (0.134,0.720) (0.317,0.623) (0.480,0.570)
(0.505,0.535) (0.152,0.970) (0.310,0.581) (0.516,0.282) (0.127,0.325) (0.307,0.862) (0.295,0.619) (0.507,0.571)
(0.512,0.767) (0.155,0.729) (0.014,0.451) (0.001,0.996) (0.298,0.970) (0.487,0.273) (0.134,0.224) (0.312,0.331)
(0.512,0.771) (0.132,0.883) (0.178,0.406) (0.310,0.843) (0.502,0.867) (0.170,0.692) (-0.001,0.993) (-0.001,0.996)
(0.135,0.927) (0.279,0.882) (0.313,0.591) (0.521,0.538) (0.161,0.301) (0.292,0.983) (0.305,0.527) (0.504,0.274)
(0.526,0.757) (0.143,0.706) (0.480,0.844) (0.173,0.889) (0.324,0.599) (0.473,0.549) (-0.018,0.890) (0.008,0.854)
(0.317,0.516) (0.506,0.457) (0.131,0.864) (0.277,0.813) (0.500,0.646) (0.169,0.627) (0.133,0.784) (0.275,0.509)
(0.503,0.416) (0.132,0.670) (0.274,0.376) (0.516,0.292) (0.019,0.932) (-0.006,0.935) (0.138,0.838) (0.287,0.847)
(0.492,0.802) (0.155,0.668) (0.302,0.520) (0.491,0.434) (0.508,0.324) (0.161,0.625) (0.153,0.681) (0.293,0.463)
(0.307,0.439) (0.506,0.272) (-0.010,0.912) (-0.012,0.887) (0.503,0.652) (0.157,0.579) (0.307,0.523) (0.493,0.461)
(0.154,0.620) (0.329,0.731) (0.146,0.721) (0.321,0.496) (0.475,0.450) (0.173,0.592) (0.327,0.430) (0.486,0.333)
(-0.029,0.846) (-0.001,0.668) (0.131,0.835) (0.328,0.871) (0.524,0.697) (0.178,0.650) (0.306,0.505) (0.501,0.532)
(0.170,0.655) (0.309,0.653) (0.485,0.487) (0.176,0.614) (0.296,0.508) (0.516,0.285) (0.000,0.971) (-0.019,0.764)
(0.138,0.671) (0.304,0.805) (0.479,0.825) (0.121,0.576) (0.296,0.599) (0.516,0.368) (0.157,0.755) (0.289,0.559)
(0.313,0.410) (0.499,0.504) (0.530,0.306) (0.167,0.594) (0.020,0.920) (-0.014,0.916) (-0.021,0.919) (-0.018,0.902)
(0.146,0.923) (0.301,0.857) (0.482,0.803) (0.167,0.720) (0.172,0.891) (0.289,0.832) (0.500,0.808) (0.156,0.652)
(0.313,0.569) (0.479,0.486) (0.287,0.607) (0.514,0.553) (0.154,0.938) (0.324,0.921) (0.497,0.876) (0.144,0.936)
(0.488,0.569) (0.134,0.684) (0.159,0.812) (0.286,0.710) (0.322,0.647) (0.486,0.543) (0.310,0.857) (0.504,0.685)
(0.008,0.874) (0.024,0.900) (0.130,0.909) (0.279,0.853) (0.477,0.761) (0.125,0.714) (0.302,0.541) (0.480,0.594)
(0.168,0.918) (0.271,0.889) (0.492,0.918) (0.148,0.918) (0.283,0.839) (0.491,0.715) (-0.017,0.912) (-0.013,0.922)
(0.176,0.902) (0.295,0.873) (0.493,0.783) (0.157,0.655) (0.310,0.625) (0.510,0.308) (0.125,0.887) (0.305,0.841)
(0.514,0.884) (0.168,0.885) (0.005,0.914) (-0.022,0.958) (0.125,0.862) (0.289,0.798) (0.326,0.889) (0.498,0.696)
(0.524,0.800) (0.148,0.667) (0.315,0.657) (0.499,0.474) (0.163,0.859) (0.289,0.732) (0.523,0.473) (0.136,0.775)
(0.270,0.848) (0.513,0.914) (0.011,0.843) (0.009,0.925) (0.511,0.838) (0.155,0.698) (0.127,0.851) (0.310,0.813)
(0.270,0.552) (0.481,0.524) (0.145,0.876) (0.293,0.630) (0.477,0.600) (0.146,0.654) (0.307,0.696) (0.493,0.585)
(0.013,0.797) (-0.016,0.882) (0.129,0.857) (0.315,0.798) (0.510,0.709) (0.146,0.794) (0.128,0.745) (0.310,0.847)
(0.315,0.612) (0.480,0.523) (0.511,0.657) (0.141,0.775) (0.325,0.757) (0.515,0.578) (-0.014,0.269) (0.026,0.955)
(0.122,0.894) (0.281,0.878) (0.485,0.271) (0.164,0.699) (0.302,0.528) (0.498,0.312) (0.283,0.547) (0.515,0.284)
(0.127,0.844) (0.285,0.711) (0.518,0.685) (0.147,0.742) (0.023,0.920) (0.006,0.954) (0.167,0.777) (0.281,0.800)
(0.489,0.776) (0.143,0.684) (0.300,0.497) (0.498,0.432) (0.169,0.424) (0.280,0.757) (0.521,0.701) (0.173,0.264)
(0.275,0.652) (0.471,0.305) (-0.012,0.973) (-0.006,0.965) (0.328,0.500) (0.474,0.409) (0.167,0.914) (0.299,0.876)
(0.478,0.821) (0.142,0.587) (0.143,0.854) (0.285,0.777) (0.488,0.712) (0.145,0.606) (0.328,0.496) (0.498,0.483)
(0.177,0.782) (0.272,0.621) (0.274,0.387) (0.472,0.520) (0.010,0.253) (-0.017,0.816) (0.505,0.832) (0.168,0.508)
(0.490,0.681) (0.135,0.870) (0.164,0.225) (0.299,0.716) (0.279,0.672) (0.475,0.668) (0.014,0.708) (0.022,0.872)
(0.173,0.730) (0.301,0.349) (0.479,0.799) (0.134,0.505) (0.297,0.347) (0.521,0.362) (0.159,0.904) (0.286,0.642)
(0.515,0.604) (0.146,0.612) (0.029,0.931) (-0.004,0.775) (0.320,0.494) (0.471,0.453) (0.163,0.901) (0.294,0.875)
(0.500,0.823) (0.132,0.621) (0.326,0.429) (0.482,0.516) (0.004,0.850) (0.006,0.544) (0.172,0.662) (0.298,0.856)
(0.520,0.823) (0.151,0.672) (0.527,0.813) (0.163,0.651) (0.175,0.736) (0.327,0.716) (0.318,0.549) (0.477,0.717)
(0.277,0.654) (0.507,0.000) (0.286,0.648) (0.493,0.460) (0.130,0.919) (0.316,0.845) (0.521,0.524) (0.128,0.594)
(0.301,0.649) (0.494,0.523) (0.017,0.522) (-0.002,0.639) (0.164,0.562) (0.304,0.594) (0.529,0.457) (0.145,0.644)
(0.179,0.621) (0.295,0.635) (0.481,0.496) (0.167,0.599) (0.286,0.605) (0.504,0.273) (0.009,0.607) (-0.018,0.715)
(0.122,0.500) (0.329,0.647) (0.319,0.827) (0.477,0.707) (0.521,0.186) (0.135,0.563) (0.135,0.475) (0.316,0.172)
(0.515,0.721) (0.171,0.444) (0.278,0.413) (0.515,0.450) (-0.002,0.751) (-0.010,0.952) (0.164,0.731) (0.321,0.668)
(0.489,0.521) (0.129,0.638) (0.330,0.633) (0.525,0.261) (0.137,0.845) (0.319,0.691) (0.475,0.903) (0.175,0.515)
(0.016,0.653) (-0.018,0.692) (0.288,0.876) (0.506,0.864) (0.141,0.715) (0.314,0.616) (0.506,0.630) (0.132,0.910)
(0.307,0.910) (0.471,0.883) (0.127,0.876) (0.280,0.908) (0.491,0.678) (0.121,0.743) (0.326,0.786) (0.484,0.609)
(-0.014,0.523) (-0.007,0.848) (0.326,0.874) (0.491,0.871) (0.146,0.671) (0.288,0.621) (0.529,0.575) (0.142,0.747)
(0.125,0.898) (0.309,0.502) (0.513,0.491) (0.142,0.597) (0.283,0.671) (0.495,0.490)
};

\end{axis}
\end{tikzpicture}
\caption{\textbf{\metric{} from recovered trajectories against the injected severity}, one point per controlled clip ($\delta=0$: faithful). Points at zero are untracked clips.}
\label{fig:corr}
\end{figure}
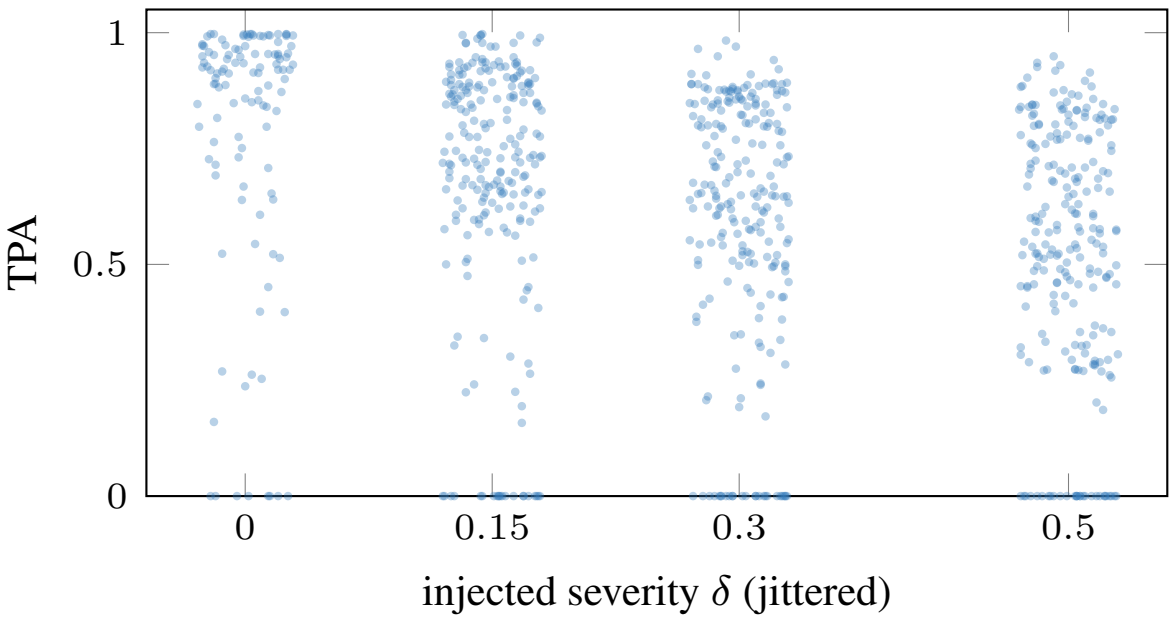

\Cref{tab:family} splits detection by family, \cref{tab:validation-tracked} repeats \cref{tab:validation} on tracked clips, \cref{tab:confusion} gives the confusion of attributed types, and \cref{fig:corr} shows the per-clip scores.

\section{Generation Settings}
\label{sec:app-generation}
Open models are run locally through the \texttt{diffusers} library at the settings of their model cards (resolution, frame count, steps, guidance), with prompt rewriting off, seed 0 (and seed 1 for the stability study), and one model on the GPU at a time. Each clip records its seed, the weight revision, the peak memory, the wall time, and every call argument; clips are written at the model's native frame rate, and time is always measured in seconds. Kandinsky-5.0-Pro is run with flex attention and the compilation call of its model card, which its sparse attention requires. The admission criteria (\cref{sec:exp-generators}) are evaluated from these records alone.

\section{Reproducibility and Disclosure}
\label{sec:app-repro}
\noindent\textbf{Frozen protocol.} The protocol fingerprint is the SHA-256 of the metric, simulator, calibration, scoring, and controlled-set sources together with the family definitions; this paper's results carry fingerprint \texttt{\protocolHash}. The freeze manifest records the thresholds, the template splits, the exclusions, and the evidence they were derived from. Every number in this paper is generated from the stored evidence files by one script; none is entered by hand. Code, scenes, prompts, first frames, and the controlled clips with their labels will be released.

\noindent\textbf{Use of AI assistants.} Large language model assistants were used extensively in this project: for implementing and testing the pipeline, running and auditing the experiments, and drafting and editing this manuscript. All scenario parameters and reference trajectories come from simulation, and no language model takes part in computing \metric{}. The author is responsible for the content.

\end{document}